\documentclass{midl} % Include author names

\usepackage{mwe} % to get dummy images
\usepackage{booktabs}
\usepackage{xcolor}
\usepackage{tikz}
\usepackage[utf8]{inputenc}
\usepackage{graphicx}
\usepackage{amsmath, amssymb}
\usepackage{multirow}

\usetikzlibrary{arrows.meta,positioning,fit,calc}

\jmlrvolume{-- Under Review}
\jmlryear{2027}
\jmlrworkshop{Full Paper -- MIDL 2027 submission}
\editors{Under Review for MIDL 2027}

\input{generated/numbers}

\newcommand{\lisch}{LiSch\xspace}

\newcommand{\unet}{U-Net\xspace}
\newcommand{\Nm}{N_\text{MLEM}}
\newcommand{\x}{\mathbf{x}}
\newcommand{\y}{\mathbf{y}}
\newcommand{\A}{\mathbf{A}}
\newcommand{\bb}{\bar{\mathbf{b}}}
\newcommand{\xh}{\hat{\mathbf{x}}_0}
\newcommand{\sth}{s_\theta}
\newcommand{\PLL}{L}
\newcommand{\sens}{\mathbf{s}}
\newcommand{\dB}{\,dB\xspace}

\newcommand{\note}[1]{}

\title[MRI-free diffusion priors for brain PET]{Validation of MRI-Free Diffusion Priors for Low-Count Brain PET Image Reconstruction}

\midlauthor{\Name{Jeremiah Fadugba\nametag{$^{1}$}}\orcid{0009-0008-1526-4195} 
\Email{jeremiah.fadugba@uct.ac.za} \\
\Name{Jonathan P. Shock\nametag{$^{1,2,3}$}} 
\orcid{0000-0003-3757-0376}
\Email{jonathan.shock@uct.ac.za} \\
\Name{James Keaveney\nametag{$^{4,5}$}} 
\orcid{0000-0003-0766-5307}
\Email{james.keaveney@ucd.ie} \\
\addr $^{1}$ Department of Mathematics and Applied Mathematics, University of Cape Town, South Africa \\
\addr $^{2}$ AI Institute, University of Cape Town, Cape Town, South Africa\\
\addr $^{3}$ INRS, Montreal, Canada \\
\addr $^{4}$ School of Physics, University College Dublin, Ireland \\
\addr $^{5}$ Department of Physics, University of Cape Town, South Africa
}

\begin{document}

\maketitle

\begin{abstract}
In resource-constrained brain positron emission tomography (PET) imaging, co-registered MRI is often unavailable or too costly to acquire, preventing MRI-guided reconstruction.
In this work, we evaluate whether a generative diffusion model trained solely on simulated standard-count brain PET phantoms (BrainWeb) can guide low-count brain PET reconstruction without MRI.
Once trained to capture brain PET images, this model is coupled with the PET acquisition physics using two iterative sampling algorithms, LiSch and PET-DDS. Rather than producing a single image, each algorithm generates random candidate reconstructions consistent with both the measured data and the learned PET image distribution; we approximate the posterior mean by averaging $16$ independent samples. Tested in 2D simulations of BrainWeb phantoms at 2.5-50\% of standard count, we compare single reconstructions and 16-sample averages with MLEM. A single posterior sample did not outperform MLEM; however, the 16-sample average outperformed MLEM at every count level, yielding PSNR gains over MLEM of $1.1$-$1.2$dB (LiSch) and 1.4-1.9dB (PET-DDS). Averaging also changed the optimal algorithm settings and which algorithm scored higher.
However, higher PSNR did not necessarily improve reconstruction in lesions with increased (hot) or decreased (cold) uptake.
At matched background noise, the LiSch average preserved hot-lesion contrast relative to MLEM, whereas PET-DDS average lost up to 12 percentage points; in a secondary analysis, doubling the iterative steps largely mitigated this deficit, though a small low-dose gap remained.
Pixel-wise uncertainty intervals derived from the spread across the 16 reconstructions, and scaled to cover the true activity in 90\% of brain voxels, missed the true value in 29-50\% of lesion voxels at the lowest count level.
MRI-free diffusion models should therefore be evaluated as posterior mean estimates, with hyper-parameters and uncertainty validated directly inside lesions.
% We release the training and validation code at \url{https://github.com/picoPET-org/mri-free-dm-pet-recon.git}
\end{abstract}


% ======================= 1 Introduction ===============
% low-count PET imaging and the existing literature → the particular challenges of low-cost
% standalone brain PET → reconstruction without CT or MRI guidance → the
% proposed diffusion-based approach → 
\section{Introduction}
\label{sec:intro}

Positron emission tomography (PET) visualizes specific physiological processes \emph{in vivo}, such as glucose metabolism, yet the high capital cost of PET systems severely restricts their access in resource-constrained settings.

Designing affordable, resource-constrained PET systems typically requires hardware trade-offs such as smaller detector rings, reduced solid-angle coverage, or less sensitive scintillator materials, that substantially reduce the number of detected coincidence events (paired gamma photons detected from positron annihilation). Combined with shorter scan durations to sustain patient throughput, these constraints also produce low-count data. Overcoming hardware-driven count deficiency provides the core physical motivation for developing advanced low-count reconstruction methods.

Low-count reconstruction is well studied, usually for lower injected activity or shorter scan time. Reconstruction algorithms such as maximum-likelihood expectation maximization (MLEM) \citep{shepp1982mlem} amplifies noise as counts fall and is stopped early, post-filtered or penalized (MAP-RDP), and many learning-based methods need paired low- and full-count images \citep{reader2021deep}.

Anatomical priors from a co-registered CT or MRI smooth PET within tissues but keep edges at their boundaries \citep{bowsher2004mri}.
% TODO: add a source for PET/CT being far more common than PET/MR.
PET/CT is far more common than PET/MR and CT-derived priors exist \citep{chan2014nlm}, but CT shows little grey--white matter contrast, so brain methods use MRI \citep{vunckx2012mri}. Standalone low-cost brain PET systems typically lack paired CT or MRI, precluding anatomically guided reconstruction.

Denoising diffusion probabilistic models (DDPMs) and score-based generative models  \citep{ho2020ddpm, song2021sde} have recently emerged as powerful priors for PET image reconstruction, learning expressive distributions of high-quality PET images, allowing a single pretrained prior to be used across count levels rather than training a separate supervised network per count level.
Rather than operating as post-hoc denoisers, diffusion priors can be coupled directly with PET acquisition physics through iterative posterior sampling or alternating optimization schemes that enforce consistency with the measured data. 
In this work, we use one prior trained without MRI, with two published sampling algorithms, likelihood scheduling (\lisch) \citep{webber2025lisch} and  PET Decomposed Diffusion Sampler (PET-DDS) \citep{singh2024sgmpet}. On a 2D simulation of BrainWeb phantoms \citep{aubertbroche2006brainweb}, where the true image and the count level (2.5--50\,\% of a reference) are known, we validated the performance of these sampling techniques with an MRI-free diffusion prior. Settings are chosen on validation data by fixed rules and frozen before testing on four subjects excluded from the prior's training, with inserted lesions it never saw. We ask:
\begin{enumerate}
    \item \textbf{Does averaging samples beat one sample and conventional reconstruction?}  Against tuned MLEM, post-filtered MLEM and MAP-RDP, and a supervised U-Net, the mean of 16 samples has a higher brain PSNR than every conventional method at every count level and is close to the U-Net; one sample does not, and the two need different settings.
    
    \item \textbf{Are lesions the prior never saw preserved?} Hot and cold lesions are regions of higher and lower tracer uptake than the surrounding tissue, and averaging both outputs with the prior trained on lesion-free data may reduce noise at the expense of lesion contrast \citep{bhadra2021hallucinations}. Because contrast alone rises with noise, we compare it with MLEM at equal background noise. At low counts the PSNR-tuned PET-DDS mean loses hot-lesion contrast that all its samples share, so averaging cannot remove it and the spread does not flag it (though increasing the step count largely resolves this); the \lisch mean keeps it.
    
    \item \textbf{Do settings chosen at one count level work at another?} The best data-fit setting (MLEM iterations in \lisch, weight $\beta$ in PET-DDS) changes with count level. On a deployed scanner, count level varies with sensitivity, activity and scan time, and no reference images exist to tune against. A Poisson discrepancy rule \citep{bertero2010discrepancy} chooses it from the data alone: for \lisch it beats copying the 10\,\% setting at the extreme count levels but loses to other
    rules at intermediate ones, and it fails for PET-DDS.
\end{enumerate}

\section{Related Work}
\label{sec:related}

\paragraph{Conventional iterative reconstruction.}
Maximum-likelihood expectation-maximization (MLEM) \citep{shepp1982mlem} and its ordered-subsets acceleration, OSEM \citep{hudson1994osem}, iteratively update the image estimate to maximize the Poisson log-likelihood of the measured data. 
Early iterations recover large structures and later ones fit statistical noise, so noise amplifies with increasing iteration regardless of the initial count level, most visibly at low counts. 
In practice, the noise is controlled via early stopping and smoothed afterwards (post-filtering), or a penalty on noisy images is added to the likelihood (penalized-likelihood or maximum a posteriori (MAP), reconstruction), e.g.\ the edge-preserving relative difference prior (RDP) \citep{nuyts2002rdp} or total-variation regularization, which penalizes the summed image gradient and favors piecewise-constant images \citep{rudin1992tv}. 
These generic penalties also blur small structures and lower their contrast at low counts.

\paragraph{Machine-learning-based reconstruction.}
Instead of a handcrafted penalty, deep-learning methods for PET \citep{reader2021deep} learn noise suppression from paired low- and full-count images. \emph{Post-reconstruction denoising} trains a convolutional neural network (CNN) to map low-count images to full-count ones \citep{xu2017200xlowdosepetreconstruction}, operating solely in the image domain. By contrast, \emph{physics-informed} methods retain data consistency by embedding neural networks within the iterative updates \citep{gong2019iterative} or by unrolling a fixed number of alternating forward--backward physics steps and learned regularization blocks for end-to-end training \citep{mehranian2021}. Both need many paired images from the target scanner and count level, which a new low-cost scanner lacks. As a reference with such data, we include a supervised U-Net denoiser per count level.

\paragraph{Diffusion models as image priors.}
Diffusion and score-based generative models \citep{ho2020ddpm,song2021sde} learn the distribution of high-quality images by reversing a progressive noise-corruption process, enabling them to serve as expressive \emph{image priors}. 
Unlike supervised reconstruction networks, diffusion priors are trained solely on target images, decoupling prior learning from the scanner forward model and count level. The physics model and measured sinogram (raw projection counts across detector angles) enter only at reconstruction, where each reverse denoising step is followed by a \emph{data-consistency} update. The physics model enters only at reconstruction where the reverse denoising step is followed by a \emph{data-consistency} update that enforces agreement with the measured sinogram. Originally developed for natural images, CT, and MRI \citep{chung2023dps,song2022solving,chung2024dds}, this framework was adapted to PET by \citet{singh2024sgmpet}, which applies several iterations of a conventional algorithm to each intermediate denoised estimate. 
How strongly the data-consistency step pulls the image towards the data sets the balance between the prior and the measured data. Likelihood scheduling (\lisch; \citealp{webber2025lisch}) automates this trade-off by matching each diffusion step to the Poisson likelihood achieved by a short MLEM run, reducing hyperparameter tuning and accelerating 3D reconstruction. Alternatively, test-time fine-tuning adapts the network during reconstruction to handle unseen tracers or scanners \citep{hashimoto2025ddip}, at the cost of per-scan optimization overhead. In this work, we compare \lisch and PET-DDS using a single pretrained diffusion network with fixed weights.

\paragraph{Anatomical guidance.}
In brain PET imaging, high-resolution anatomical information from co-registered MRI has been investigated to mitigate partial-volume effects and improve spatial resolution.  MRI-guided priors smooth PET within regions that look uniform on MRI while keeping edges at anatomical boundaries \citep{bowsher2004mri,ehrhardt2016}; networks take the MRI as an extra or sole input \citep{serrano2020pet,gong2019dip} or condition diffusion models on it \citep{singh2024sgmpet,gong2024pet,hashimoto2025ddip}, including priors personalized from other subjects' PET registered via the patient's MRI \citep{webber2026personalized}. However, such approaches obviously hugely increase cost, motivating the development of reconstruction methods that can achieve comparable improvements without external MRI or CT.

\section{Background and methods}
\label{sec:methodology}
\label{sec:background}
\label{sec:setup}

\subsection{Models}
\label{sec:models}
PET reconstruction estimates a tracer activity image $\x$ from coincidence counts $\y$ recorded in a sinogram. The PET forward model predicts the expected counts $\bar\y=\A\x+\bb$, where the system matrix $\A$ accounts for projection geometry, scanner resolution, attenuation and detector sensitivity and $\bb$ gives the expected counts from scatter and random coincidences. We model the bin counts as independent Poisson variables. The Poisson log-likelihood $\PLL(\x)$ measures how well the predicted counts agree with the observed counts. Maximum-likelihood expectation maximization (MLEM) increases this likelihood with successive updates. With continued iteration, unregularized MLEM tends to amplify image noise particularly under low-count conditions.

% \red{In positron emission tomography (PET), an unknown non-negative radio-tracer activity image $\mathbf{x} \in \mathbb{R}_{\ge 0}^n$ is related to measured sinogram coincidence counts $\mathbf{y} \in \mathbb{Z}_{\ge 0}^m$ via an independent Poisson measurement model, $y_i \sim \mathrm{Poisson}(\bar{y}_i)$, with expected counts $\bar{\mathbf{y}} = \mathbf{A}\mathbf{x} + \bar{\mathbf{b}}$. Here, $\mathbf{A} \in \mathbb{R}_{\ge 0}^{m \times n}$ is the scanner system matrix modeling geometric forward projection, point-spread-function (PSF) resolution, attenuation, and detector sensitivity $\mathbf{s} = \mathbf{A}^\top \mathbf{1}$, while $\bar{\mathbf{b}} \in \mathbb{R}_{>0}^m$ denotes expected background counts (randoms and scatter). 

% Classical reconstruction maximizes the Poisson log-likelihood $L(\mathbf{x}) = \sum_{i=1}^m [y_i \log \bar{y}_i - \bar{y}_i]$ via MLEM or penalized-likelihood estimation. At low counts, maximizing $L(\mathbf{x})$ directly amplifies noise. Rather than regularizing $L(\mathbf{x})$ with handcrafted local smoothness penalties or conditioning on a co-registered structural MRI, we decouple prior learning from the acquisition physics by training an unconditional score-based diffusion model $s_\theta(\mathbf{x}_t, t)$ on clean reference PET images and coupling its reverse-time denoising trajectory with Poisson data-consistency updates $\mathcal{D}_t$ driven by $L(\mathbf{x})$ at inference.}

\subsubsection{MRI-free Diffusion prior and Sampling.} We train an ADM U-Net \cite{dhariwal2021adm} ($\approx$40\,M parameters) using high quality PET images with no MRI and no measured data. During training, we add Gaussian noise at different levels and learn to denoise the images using the score-based method from \citet{song2021sde}. The trained model serves as the prior used in this work.

A sampler starts from Gaussian noise and runs for $T$ steps to produce one reconstruction. At each step, the trained model proposes a denoised image, the data consistency step checks whether the counts predicted by this image agree with the measured counts and adjust the image as needed. A diffusion update then prepares the corrected image for the next, lower noise level \cite{song2021ddim}. The corrected image from the last step is the sample.

\subsubsection{Data Consistency}
During reconstruction, the diffusion model generates image candidates based on its learned image prior, which encourages high signal-to-noise ratio but does not inherently guarantee agreement with the activity distribution. To bridge this gap, a data consistency module is incorporated into the reverse diffusion sampling process such that the image from the prior is constrained using the actual PET measurement data.

The two samplers used in this study, LiSch and PET-DDS, share the same prior but differ in their data-consistency updates. 
At step $t$, $\mathcal{D}_t$ adjusts the network's estimate $\xh$ using the measured counts. 
Because the diffusion network is trained on images normalized by their mean activity over emitting voxels, its predicted estimate $\xh$ lies on a normalized scale. Before applying data consistency, both samplers enforce non-negativity by clipping negative values in $\xh$ to zero ($\xh^{+} = \max(\xh, 0)$) and rescale the estimate by $c$ to map it back into the physical count domain of the PET forward model.
For $c$, we use the approximate mean activity over the emitting region of a one-iteration ordered-subsets expectation maximization (OSEM) image (\appendixref{app:impl}).

\paragraph{PET-DDS.}
The PET-DDS update \cite{singh2024sgmpet} seeks a nonnegative activity image $\x$ with a high Poisson log-likelihood.
It penalizes squared differences from the scaled denoised estimate $c\,\xh^{+}$.
A larger weight $\beta$ makes deviations from that estimate more costly.
The factor $1/c$ returns the corrected image to the network's scale.
\begin{equation}
    \label{eq:dds}
    \mathcal{D}_t(\xh)\approx \frac{1}{c}\arg\max_{\x\ge\mathbf{0}}
    \left[\PLL(\x)-\frac{\beta}{2}\big\|\x-c\,\xh^{+}\big\|_2^2\right].
\end{equation}
We approximate this update with 20 solver iterations (\appendixref{app:impl}).

\paragraph{LiSch.}
The LiSch update \cite{webber2025lisch} uses a log-likelihood target at each diffusion step. To set the targets, LiSch runs MLEM from a uniform image and records the log-likelihood before each of the $\Nm$ iterations.
It interpolates these values across the $T$ diffusion steps.
LiSch adjusts any estimate below the target until its log-likelihood approximately reaches that target (\algorithmref{alg:lisch}).
We call $\Nm$ the LiSch data-fit level.

\subsubsection{Sample Averaging and Uncertainty}
The posterior mean is the expected activity image given the measured counts. However, computing it directly requires integrating over the distribution of possible images. Since each run returns one sample from the sampler's approximation to the distribution, we use the average of the repeated runs on the same measured data as our estimate of the posterior samples.

We compare a single sample with the mean of 16 independent samples.
% pairing each random noise draw \(+\mathbf{z}\) with its negation \(-\mathbf{z}\) pushes paired reconstructions in opposite directions around the mean so random errors partially cancel when averaged; "partial" coupling simply negates only the initial noise while leaving intermediate noise draws independent.
We also average eight samples arranged in four independent \emph{antithetic pairs} \cite{jia2025antithetic}, a variance reduction technique that pairs samples driven by opposite noise realizations. Within each pair, LiSch uses opposite Gaussian noise at initialization and at every diffusion step. PET-DDS pairs the initial noise and uses independent noise in subsequent steps.

\paragraph{Uncertainty intervals.} To verify whether our model's spatial uncertainty estimates accurately bound true reconstruction errors, we construct pixel-wise 90\% prediction intervals around the mean reconstructed image $\bar\x_K$ using the pixel-wise standard deviation $\boldsymbol\sigma_K$ across $K$ posterior mean. We compare uncalibrated Gaussian intervals ($\bar\x_K \pm 1.645\boldsymbol\sigma_K$) against empirically calibrated intervals ($\bar\x_K \pm \hat\kappa\boldsymbol\sigma_K$). Using conformal risk control \cite{angelopoulos2022crc} on $N=20$ calibration slices, we choose the smallest multiplier $\hat\kappa$ satisfying
\begin{equation}
    \label{eq:crc_main}
    \frac{N}{N+1}\hat R(\kappa) + \frac{1}{N+1} \le \alpha,
    \qquad \alpha = 0.1,
\end{equation}
where $\hat R(\kappa)$ is the average fraction of brain pixels whose ground-truth intensity falls outside the interval. With $N=20$ and $\alpha=0.1$, this caps the calibration miscoverage rate at $\hat R(\hat\kappa) \le 0.055$. Because these 20 slices are also used to select reconstruction settings, the resulting intervals may be slightly optimistic; accordingly, we evaluate average pixel-level coverage across the test slices.

% \paragraph{Uncertainty intervals.} We compare nominal Gaussian intervals $\bar\x_K\pm1.645\boldsymbol\sigma_K$ with calibrated intervals $\bar\x_K\pm\hat\kappa\boldsymbol\sigma_K$. Conformal risk control \cite{angelopoulos2022crc} selects the smallest multiplier on a grid satisfying
% \begin{equation}
%     \label{eq:crc}
%     \frac{N}{N+1}\hat R(\kappa)+\frac{1}{N+1}\le\alpha,
%     \qquad N=20,\quad\alpha=0.1,
% \end{equation}

% where $\hat R$ is the mean fraction of uncovered brain pixels across calibration slices, averaging realizations within each slice. Thus $\hat R(\hat\kappa)\le0.055$. The same 20 slices select reconstruction settings and calibrate intervals; this post-selection reuse can make calibration optimistic. Together with non-exchangeable calibration and test slices, it prevents a distribution-free coverage claim here. We report empirical marginal coverage, not guaranteed coverage of a particular lesion.

\subsubsection{Classical and supervised approaches.}
We include one-iteration OSEM with 34 subsets, MLEM with tuned stopping, and MLEM with tuned stopping and Gaussian post-filtering. We also test maximum a posteriori reconstruction with a relative difference penalty (MAP-RDP) \cite{nuyts2002rdp}.
We tune the penalty weight for both MAP-RDP variants. One fixes the edge parameter at 2 and the other tunes it (\appendixref{app:impl}).

For each count level, we train a residual U-Net \cite{Ronneberger2015-xy} to map tuned MLEM images to their reference images. The U-Net uses the same 14 training phantoms as the diffusion prior for the held-out evaluation (\appendixref{app:methods}).

\subsection{Data}
\label{sec:data}
% \paragraph{Simulation.}
Following \citet{singh2024sgmpet}, we use the 20 public BrainWeb digital brain phantoms \cite{aubertbroche2006brainweb} consisting of three simulated PET activity maps per phantom. Images contain $128\times128$ pixels with 2\,mm spacing. The acquisition model represents a single ring of a GE Discovery MI scanner, including attenuation and a 4.5\,mm full-width-at-half-maximum (FWHM) resolution model. Noise-free projections are generated on a 1\,mm grid and reconstructed on a 2\,mm grid to avoid using identical discretizations for simulation and reconstruction.

We report simulated dose as a percentage of a reference level of 100 expected true coincidences per mm$^3$ of emitting volume.
The main count levels are 2.5, 5, 10 and 50\,\%.
We add a uniform background for scatter and random coincidences.
We match its expected total to the expected true counts to keep the background fraction fixed at 50\,\% as the total count level changes.
We generate independent Poisson sinograms at each level and call them \emph{noise realizations}.

\paragraph{Subject partitions.}
We reserve phantom 54 (246 slices) for early stopping and phantom 04 for development.
The validation set uses 20 slices of phantom 04's second activity map with three noise realizations per count level.
The development test set uses 80 slices of its first activity map with ten realizations per level.

We train an 18-subject version of the diffusion prior on the other 18 phantoms and use it for development experiments and all diffusion tuning.
For the held-out test on phantoms 05, 18, 42 and 45, we retrain the prior on the remaining 14 phantoms.
We carry over the settings selected with the 18-subject prior, whose training set included these four test phantoms.

\paragraph{Lesions.}
We add up to three elliptical hot lesions per slice to the validation and test sets. Cold lesions use the same shapes and reduce local uptake by 50--80\,\% at their centers. We score lesions with at least 90\,\% of their area inside the brain mask; on the development subject, 99 of 133 lesions meet this criterion, spanning 64 of 80 slices.

\subsection{Evaluation}
\label{sec:metrics}
\label{sec:stats}

We score images on their original reconstruction scale without intensity rescaling.
We average image and contrast scores across noise realizations, then compare methods on the same slices.

\paragraph{Image accuracy.}
Our primary metric is peak signal-to-noise ratio (PSNR) within the brain mask.
We also report structural similarity (SSIM) \cite{wang2004ssim} and normalized root mean squared error (NRMSE) within the mask.
Relative grey-matter bias is the signed percentage difference in mean grey-matter activity from the reference (\appendixref{app:impl}).

\paragraph{Lesion contrast at matched noise.}
The contrast recovery coefficient (CRC) measures how much of the reference lesion-to-background contrast is recovered. A CRC of 1 indicates full recovery.
Background variability (BGV) is the average relative variation in background activity across Poisson noise realizations \cite{webber2025lisch,singh2024sgmpet}.
For each slice, we interpolate the MLEM contrast at the method's BGV using iterations 1--300. The difference $\Delta\mathrm{CRC}$ is positive when the method recovers more contrast than MLEM at the same BGV.

% \paragraph{Paired comparisons.} Methods are compared on the same slices after averaging image and lesion metrics over noise realizations. Paired differences and bootstrap confidence intervals follow a pre-specified hierarchical protocol (\appendixref{app:report}): on the development subject ($n=80$ slices), we report median per-slice paired differences with 95\% percentile bootstrap confidence intervals (10,000 resamples) and Holm-adjusted Wilcoxon signed-rank tests, requiring the CI to exclude zero, $p_{\mathrm{adj}} < 0.05$, and a median effect exceeding the reference method's across-realization standard deviation. On the four unseen subjects, we report the mean of per-subject median paired differences with a two-stage bootstrap 95\% CI (resampling subjects, then slices within subject), requiring the CI to exclude zero and all four subject medians to share the same sign.

\paragraph{Statistical analysis.} Methods are compared on the same slices, with each metric first averaged over noise realizations. On the development subject ($n=80$ slices), we report median paired differences with 95\,\% percentile bootstrap CIs (10{,}000 resamples) and Wilcoxon signed-rank tests \cite{wilcoxon1945}, Holm-corrected within each comparison family \cite{holm1979}. A claim requires a CI excluding zero, $p_{\mathrm{adj}}<0.05$, and a median effect exceeding the reference method's across-realization SD. On the four held-out subjects, we average the per-subject median differences, with a two-stage bootstrap 95\,\% CI (subjects, then slices). A claim requires the CI to exclude zero and all four subject medians to share its sign.
\section{Results}
\label{sec:results}
\subsection{Averaged estimators outperform classical baselines}
\label{sec:res-main}

To determine whether an MRI-free diffusion prior yields more accurate images than standard reconstruction, we reconstructed the four held-out brain phantoms at all four count levels with every method and compared them. We found that the mean of 16 of both samplers beat the classical approach at every dose with positive paired differences (\tableref{tab:abs}). The gain of \lisch and PET-DDS over MLEM is \tb{A12}{LiSch-PM-MLEM@range}{est}\dB and \tb{A12}{DDS-PM-MLEM@range}{est}\dB respectively. Within the classical approaches, the gain is less. Filtered MLEM gains +0.14 to +0.25 \dB  and MAP-RDP +0.23 to +0.46 \dB. Also, a single sample is not enough to beat the classical approach as a single \lisch sample is about equal to MLEM ($-$0.17 to +0.03\dB). It is clearly worse at 5\% and never clearly better. A single PET-DDS sample is worse than MLEM by 0.4–0.8\dB. 

However, against the supervised U-Net, the two samplers behave differently: the PET-DDS mean ties the U-Net at every dose (differences under 0.1 dB), whereas the LiSch mean trails the U-Net by 0.22--0.69\dB on the held-out phantoms (\figureref{fig:forest-psnr}; 0.18--0.37\dB on the development brain), clearly at 5, 10 and 50\%. 

On the development brain, the posterior mean also reduces the grey matter region underestimation (\figureref{fig:gm-bias}). MLEM bias for grey matter is \tb{A14}{MLEM@all}{gmrange}\,\% from 2.5\% to 50\% while LiSch mean cuts this to \tb{A14}{LiSch-PM@all}{gmrange}\,\%. 
Hence, an MRI-free diffusion prior can beat classical reconstruction by a clear margin, but only if we average several samples. With averaging, PET-DDS reaches the level of a supervised U-Net, while using one prior for all count levels rather than one network per count level.

% Body regenerated by make_assets.py.
\begin{table}[!htb]
\floatconts
  {tab:abs}
  {\caption{Brain-mask accuracy on the four held-out phantoms ($K$: samples averaged). $\Delta$PSNR is the mean of the per-subject median paired PSNR difference from MLEM (dB). Bold: best per column. $^\ast$ meets the statistical significance rule, $^\dagger$ exploratory comparison.}}
  {\centering\footnotesize\setlength{\tabcolsep}{3pt}\begin{tabular}{@{}l@{\hspace{8pt}}cccc@{\hspace{8pt}}cccc@{}}
\toprule
 & \multicolumn{4}{c}{2.5\,\%} & \multicolumn{4}{c}{5\,\%} \\
\cmidrule(lr){2-5}\cmidrule(lr){6-9}
Method & PSNR & SSIM & NRMSE & $\Delta$PSNR & PSNR & SSIM & NRMSE & $\Delta$PSNR \\
\midrule
MLEM & 14.44 & 0.414 & 0.317 & -- & 15.13 & 0.485 & 0.292 & -- \\
Filtered MLEM & 14.58 & 0.422 & 0.313 & +0.14$^\ast$ & 15.19 & 0.480 & 0.292 & +0.15\phantom{$^\ast$} \\
MAP-RDP$^\dagger$ & 14.89 & 0.478 & 0.299 & +0.23$^\ast$ & 15.63 & 0.518 & 0.276 & +0.44$^\ast$ \\
\addlinespace[3pt]
U-Net$^\dagger$ & \textbf{15.91} & 0.540 & \textbf{0.270} & +1.35$^\ast$ & \textbf{16.65} & 0.596 & \textbf{0.248} & +1.46$^\ast$ \\
\addlinespace[3pt]
LiSch ($K{=}1$) & 14.48 & 0.463 & 0.315 & $-$0.00\phantom{$^\ast$} & 14.89 & 0.485 & 0.302 & $-$0.17$^\ast$ \\
LiSch ($K{=}16$) & 15.60 & 0.546 & 0.280 & +1.24$^\ast$ & 16.26 & 0.592 & 0.259 & +1.22$^\ast$ \\
\addlinespace[3pt]
PET-DDS ($K{=}1$)$^\dagger$ & 13.59 & 0.448 & 0.353 & $-$0.81$^\ast$ & 14.34 & 0.508 & 0.324 & $-$0.62$^\ast$ \\
PET-DDS ($K{=}16$) & 15.80 & \textbf{0.549} & 0.274 & +\textbf{1.43}$^\ast$ & 16.58 & \textbf{0.608} & 0.250 & +\textbf{1.55}$^\ast$ \\
\midrule
 & \multicolumn{4}{c}{10\,\%} & \multicolumn{4}{c}{50\,\%} \\
\cmidrule(lr){2-5}\cmidrule(lr){6-9}
Method & PSNR & SSIM & NRMSE & $\Delta$PSNR & PSNR & SSIM & NRMSE & $\Delta$PSNR \\
\midrule
MLEM & 15.82 & 0.550 & 0.269 & -- & 17.38 & 0.667 & 0.225 & -- \\
Filtered MLEM & 15.94 & 0.550 & 0.266 & +0.17$^\ast$ & 17.65 & 0.677 & 0.218 & +0.25$^\ast$ \\
MAP-RDP$^\dagger$ & 16.29 & 0.586 & 0.255 & +0.33$^\ast$ & 18.02 & 0.695 & 0.209 & +0.46$^\ast$ \\
\addlinespace[3pt]
U-Net$^\dagger$ & \textbf{17.40} & 0.643 & \textbf{0.228} & +1.54$^\ast$ & \textbf{19.26} & 0.751 & 0.185 & +1.84$^\ast$ \\
\addlinespace[3pt]
LiSch ($K{=}1$) & 15.80 & 0.572 & 0.271 & +0.03\phantom{$^\ast$} & 17.15 & 0.683 & 0.234 & $-$0.14\phantom{$^\ast$} \\
LiSch ($K{=}16$) & 16.84 & 0.631 & 0.240 & +1.07$^\ast$ & 18.55 & 0.730 & 0.198 & +1.19$^\ast$ \\
\addlinespace[3pt]
PET-DDS ($K{=}1$)$^\dagger$ & 15.12 & 0.565 & 0.296 & $-$0.51$^\ast$ & 16.80 & 0.681 & 0.245 & $-$0.41\phantom{$^\ast$} \\
PET-DDS ($K{=}16$) & 17.38 & \textbf{0.661} & \textbf{0.228} & +\textbf{1.63}$^\ast$ & 19.24 & \textbf{0.767} & \textbf{0.184} & +\textbf{1.92}$^\ast$ \\
\bottomrule
\end{tabular}
}
\end{table}

\begin{figure}[!htb]
\floatconts
  {fig:qual}
  {\caption{Development slice \misc{qualslice} at 2.5 and 50\,\% (median LiSch-mean PSNR at 2.5\,\%).}}
  {\includegraphics[width=\linewidth]{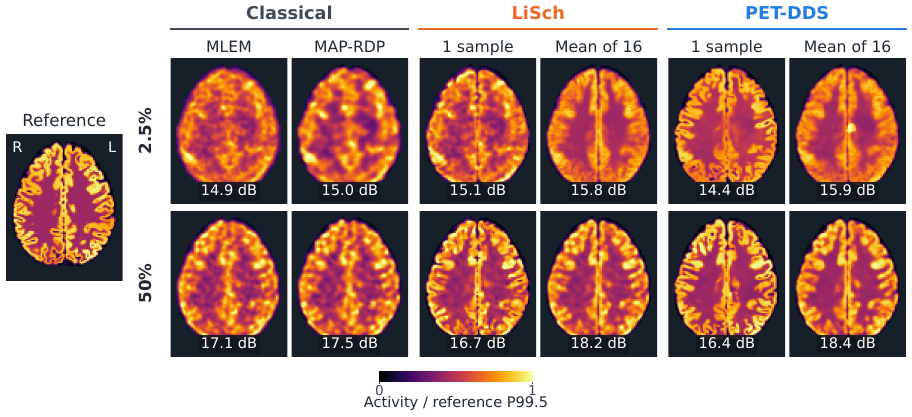}}
\end{figure}

\subsection{Impact of Sample Averaging and Variance Reduction}
\label{sec:res-why}

We investigated the effect of averaging $K \in \{1, 4, 8, 16\}$ posterior samples on reconstruction quality, optimal hyper-parameters, and runtime. Averaging rapidly improved image quality: $K{=}4$ samples enabled \lisch to surpass tuned MLEM across all validation doses (\figureref{fig:pm}), while increasing $K$ from 1 to 16 for PET-DDS at 2.5\% dose raised validation PSNR from 13.66\dB to 16.18\dB (a +2.52\dB gain; \figureref{fig:pm}(b)). Because averaging $K$ samples suppresses sampling variance by $1/K$ while leaving systematic bias unchanged, optimal hyper-parameters shifted toward lower-bias, higher-variance regimes. For instance, \lisch's optimal step count at 2.5\% dose increased from $T{=}5$ ($K{=}1$) to $T=50$ ($K{=}16$).

\begin{figure}[htbp]
\floatconts
  {fig:pm}
  {\caption{Validation brain-mask PSNR gain over tuned MLEM against the number of averaged samples $K$, at the frozen (a) single-sample settings (diagnostic only) and (b) posterior-mean settings.}}
  {\includegraphics[width=\linewidth]{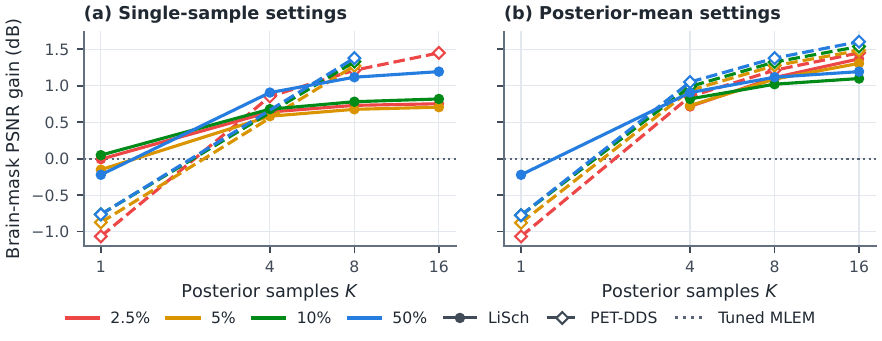}}
\end{figure}

Consequently, method rankings inverted depending on the estimator: \lisch led PET-DDS at $K{=}1$ across all development doses (+0.57 to +1.10 dB), whereas the $K{=}16$ PET-DDS mean outperformed \lisch by 0.11–0.37 dB on the development set (reaching statistical significance only at 50\% dose) and across 5\%–50\% doses on the held-out test brains (with no clear difference at 2.5\%). 
Finally, on the development subject, 4 antithetic pairs ($K{=}8$) achieved similar PSNR (+0.02 to +0.07 dB) to 16 independent samples in \misc{antiratio}$\times$ of the runtime. On a single GPU, 2D 16-sample inference required \les{LiSch-PM}{10}{runtime}--\les{LiSch-PM}{2.5}{runtime}\,s/slice for \lisch and ~11 s/slice for PET-DDS ($T{=}25$), compared with 0.5–2 s for MAP-RDP and 0.02–0.05 s for MLEM + U-Net (\appendixref{app:extra}). Antithetic pairing therefore reduces the measured cost without a meaningful PSNR loss in this evaluation.

% substantiate the central bias–variance showing immediately that averaging alone lifts single-sample LiSch above tuned MLEM by $K=4$ and that retuning for the posterior mean further boosts accuracy.

\subsection{Lesion Contrast Recovery and Hyperparameter Sensitivity}
\label{sec:res-lesion}

Because global image quality metrics such as PSNR can mask the contrast loss of small, out-of-distribution pathologies caused by healthy-brain priors \citep{Mehranian2017,Mason2020}, we inserted synthetic "hot" and "cold" lesions into the held-out brain phantoms and evaluated contrast recovery coefficient (CRC) at matched background variability (BGV). We pre-specified three hypotheses for hot lesions: PET-DDS mean loses contrast relative to MLEM (L1), the \lisch mean is equivalent to MLEM within $\pm 0.05$ CRC (L2), and \lisch outperforms PET-DDS (L3). Similarly, corresponding cold-lesion hypotheses were made: C1–C3, with C2 testing non-inferiority within $-0.05$ CRC. The $0.05$ CRC margins were set after seeing the development results. 

\textbf{Hot and Cold Lesion Recovery.} On the four held-out brains (\tableref{tab:lesabs}), PET-DDS suffered substantial hot-lesion loss at low count levels, supporting L1 across 2.5\%–10\% doses: at matched noise, PET-DDS trailed MLEM by 12.4, 9.0, and 4.4 percentage points at 2.5\%, 5\%, and 10\% doses, respectively (e.g., recovering 58\% raw contrast vs. 70\% for MLEM and 73\% for LiSch at 2.5\%), whereas no loss occurred at 50\% dose. 
Conversely, \lisch preserved hot-lesion contrast across all doses, showing small positive gains over MLEM (+0.021 to +0.035 CRC). 

Formal equivalence (L2) held at 10\% and 50\% doses; at 2.5\% and 5\%, equivalence was not established after Holm correction (adjusted $p = 0.076$ at both doses). Consequently, \lisch significantly outperformed PET-DDS on hot lesions at 2.5\%–10\% doses by 7.5–13.6 percentage points (supporting L3), with parity at 50\%.

% Table tab:lesabs (\input by sections/04_results.tex); tabular body regenerated by make_assets.py: generated/tab_l05_abs.tex.
\begin{table}[tbp]
\floatconts
  {tab:lesabs}
  {\caption{Hot lesions on the four held-out phantoms: mean CRC (1 = perfect) and BGV over slices with a scored lesion; MLEM at its frozen iteration count. Smoothing lowers both, so tests L1--L3 compare CRC at matched noise (\figureref{fig:forest-lesion}).}}
  {\small\begin{tabular}{lcccccccc}
\toprule
 & \multicolumn{2}{c}{2.5\,\%} & \multicolumn{2}{c}{5\,\%} & \multicolumn{2}{c}{10\,\%} & \multicolumn{2}{c}{50\,\%} \\
\cmidrule(lr){2-3}\cmidrule(lr){4-5}\cmidrule(lr){6-7}\cmidrule(lr){8-9}
Method & CRC & BGV & CRC & BGV & CRC & BGV & CRC & BGV \\
\midrule
MLEM & 0.701 & 0.130 & 0.831 & 0.137 & 0.906 & 0.138 & 0.958 & 0.101 \\
U-Net & 0.717 & 0.165 & 0.794 & 0.158 & 0.867 & 0.151 & 0.940 & 0.126 \\
LiSch, mean of 16 & 0.726 & 0.143 & 0.823 & 0.130 & 0.931 & 0.144 & 0.981 & 0.109 \\
PET-DDS, mean of 16 & 0.579 & 0.163 & 0.702 & 0.155 & 0.812 & 0.142 & 0.979 & 0.128 \\
\bottomrule \\
% \multicolumn{9}{l}{\scriptsize 262 slices with a scored lesion (four subjects), 10 realisations each.} \\
\end{tabular}
}
\end{table}

% Hot lesions on the unseen subjects (frozen configurations, 14-subject prior): mean CRC (1 = perfect) and BGV over the
%   slices with a scored lesion, four subjects pooled, each slice averaged over its realisations. Smoothing lowers both, so the
%   pre-specified tests L1--L3 compare CRC at matched noise (\figureref{fig:forest-lesion}). MLEM: at its frozen iteration count, read from the
%   contrast--noise curves that these tests use. Only the methods below were run on these lesion sets.

For cold lesions, \lisch satisfied non-inferiority across all evaluated doses (2.5\%–10\%) (C2 supported), while PET-DDS unexpectedly avoided contrast loss and slightly exceeded both MLEM (+0.024 to +0.068 CRC) and \lisch (C1 and C3 not supported), indicating that the signal loss in PET-DDS is specific to hot lesions.

\textbf{Mechanism and Mitigation.} Diagnostic experiments on the development brain at 2.5\% dose suggested that this contrast deficit depends strongly on hyperparameter selection. 
First, sample averaging reduced noise without altering lesion contrast: $K=16$ PET-DDS samples yielded virtually identical raw CRC to a single sample (0.555 vs. 0.559) while halving BGV (0.408 to 0.195), which shifted the matched-noise MLEM operating point and narrowed the CRC gap (from $-0.388$ to $-0.146$). Second, applying post-hoc MLEM iterations to the PET-DDS mean until reaching the target data consistency raised raw CRC (0.555 to 0.648) at the expense of higher BGV (0.195 to 0.243), leaving the matched-noise deficit intact ($-0.175$). 

However, the validation sweep (\figureref{fig:lesion}) showed that the frozen PET-DDS configuration—selected strictly for peak global PSNR—yielded the lowest hot-lesion CRC among all candidates within 0.5 dB of the optimal PSNR. In a secondary analysis, increasing PET-DDS sampling steps from $T=25$ to $T=50$ largely resolved this trade-off on the held-out brains, achieving statistical equivalence with MLEM at 5\% and 10\% doses and reducing the 2.5\% dose gap to 0.046 CRC. At 5\%, CRC was still significantly below MLEM (\tb{L09}{INF-14subjects@DDS-PM-T50DCRC-vs-MLEM@5}{est}).

\begin{figure}[t]
\floatconts
  {fig:lesion}
  {\caption{Hot-lesion contrast. (a) CRC against BGV on the development test set; open markers: one sample, filled: mean of 16. (b) Validation sweep (means of 8): filled points are within 0.5\,dB of the best PSNR, rings mark the frozen PET-DDS settings, shading is $\pm1$ MLEM CRC SD across realizations.}}
  {\includegraphics[width=.8\linewidth]{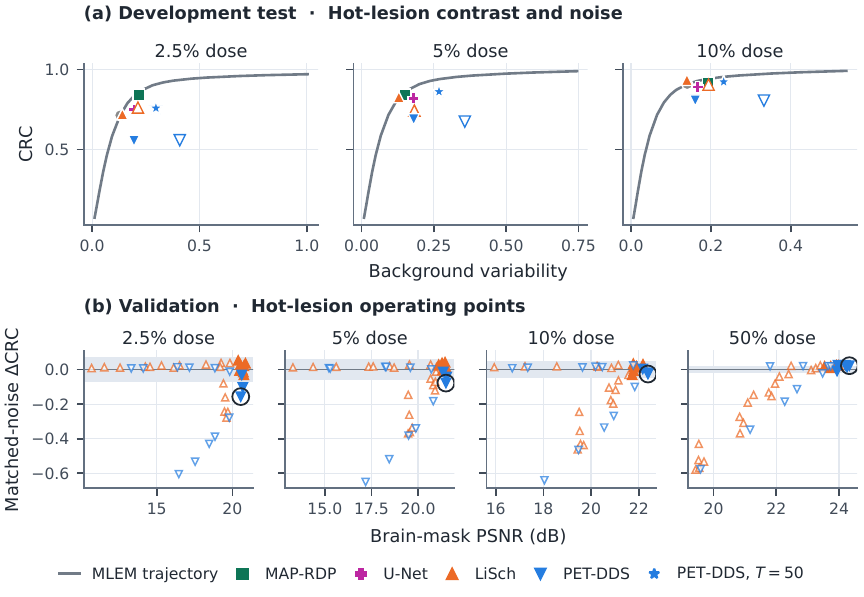}}
\end{figure}

% Hot-lesion fidelity. (a) Mean CRC and BGV over scored development slices. Open markers show single samples and filled triangles show means of 16. (b) Validation sweep with means of eight. Filled points are within 0.5\,dB of the sampler's best brain-mask PSNR. Rings mark the frozen PET-DDS trajectory settings and shading spans one MLEM across-realization CRC SD on either side of zero.
\subsection{Brain-wide calibration does not ensure lesion coverage}
\label{sec:res-unc}
\textbf{Brain-wide coverage.} Nominal Gaussian 90\,\% intervals from the raw \lisch spread miss \unc{LiSch-PM}{2.5}{gauss}--\unc{LiSch-PM}{10}{gauss} of development-subject brain voxels. Calibration reduces miscoverage to \unc{LiSch-PM}{50}{conf}--\unc{LiSch-PM}{2.5}{conf} for \lisch and \unc{DDS-PM}{50}{conf}--\unc{DDS-PM}{2.5}{conf} for PET-DDS (\figureref{fig:uncertainty}). On unseen subjects, mean miscoverage is \tb{L10}{LiSch-PM@all}{meanrange} and \tb{L10}{DDS-PM@all}{meanrange}, respectively. Every subject remains below 0.10 for PET-DDS; one reaches \tb{L10}{LiSch-PM@2.5}{max} and \tb{L10}{LiSch-PM@5}{max} for \lisch at 2.5 and 5\,\% (\figureref{fig:uncertainty}). Calibration achieves the 90\% brain-wide target on average in practice, though reusing validation slices and testing on unseen anatomies prevent a formal coverage guarantee. %(\sectionref{sec:tuning})

\textbf{Lesion coverage.} At 2.5\,\%, lesion miscoverage is \unc{LiSch-PM}{2.5}{les} for \lisch and \unc{DDS-PM}{2.5}{les} for PET-DDS on the development subject, and \tb{L10}{LiSch-PM@2.5}{lesmean} and \tb{L10}{DDS-PM@2.5}{lesmean} on unseen subjects (\figureref{fig:coverage}). The \lisch spread distinguishes lesion from background voxels more consistently than PET-DDS (\appendixref{app:extra}), but this does not ensure adequate intervals. Calibrating specifically on validation lesion voxels reduces development-subject lesion miscoverage to at most \tb{L08}{LiSch-PM@2.5}{lesmisles} for \lisch, with \tb{L08}{LiSch-PM@10}{widthratio}--\tb{L08}{LiSch-PM@2.5}{widthratio}$\times$ wider intervals; PET-DDS still misses \tb{L08}{DDS-PM@2.5}{lesmisles} at 2.5\,\%. Brain-wide calibration can therefore conceal substantial local error, and lesion-specific calibration helps only within the limits demonstrated here.

\begin{figure}[!htb]
\floatconts
  {fig:coverage}
  {\caption{Brain-wide calibrated intervals on held-out hot-lesion slices at 2.5\,\%. (a) Median slice by PET-DDS lesion miscoverage: reference with the scored lesion in cyan (the bright spot above is under 90\,\% in the brain mask, so not scored) and the profile along the white line. (b) Brain and lesion miscoverage against $\kappa$.}}
  {\includegraphics[width=\linewidth]{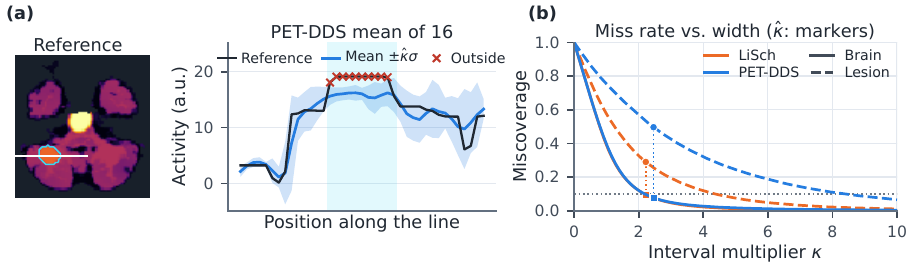}}
\end{figure}
% Brain-wide calibrated intervals on held-out hot-lesion slices at 2.5\,\% dose. (a) Slice with the median PET-DDS lesion miscoverage (subject \misc{covsubject}, slice \misc{covslice}, realization 0): reference with the scored lesion in cyan (the bright lesion above it lies less than 90\,\% in the brain mask and is not scored), and values along the white line; crosses mark brain voxels outside $\bar\x_K\pm\hat\kappa\boldsymbol\sigma_K$. (b) Miscoverage of brain (solid) and lesion (dashed) voxels against $\kappa$, averaged as in \figureref{fig:uncertainty}; markers show the calibrated $\hat\kappa$.}

\subsection{Reference-Free Data-Consistency Selection via the Discrepancy Principle}
\label{sec:res-dose}
Because target-dose ground truth is rarely available when deploying reconstruction methods on new scanners or unseen count levels, we evaluated whether the data-consistency weight (which is the primary hyperparameter sensitive to dose) can be selected solely from measured sinograms. 
Under Poisson statistics, a well-calibrated reconstruction should yield a normalized data-discrepancy ratio $\rho \approx 1$, whereas $\rho < 1$ indicates noise overfitting and $\rho > 1$ indicates underfitting. We compared selecting the hyperparameter where $\rho$ approaches unity (“discrepancy transfer”) against three reference-free or interpolation baselines: (i) transferring a fixed hyperparameter tuned at the 10\% dose, (ii) matching the data-fit level where MLEM reaches $\rho=1$, and (iii) interpolating hyper-parameters across calibrated doses via a log–log linear fit. 

\textbf{Performance and Failure Modes.} Compared with naively transferring the 10\% dose configuration (\tableref{tab:transfer}), discrepancy transfer improved \lisch PSNR at extreme count levels—gaining $+1.25\text{ dB}$ at 2.5\% dose and $+0.93\text{ dB}$ at 50\% dose (where it recovered the exact validation-tuned hyperparameter)—while matching the 10\% baseline at 5\% dose and consistently outperforming MLEM by $+0.74$ to $+1.09\text{ dB}$. 
However, it remained $0.26\text{ dB}$ below oracle per-dose tuning at 2.5\% dose. More critically, when evaluated on two unseen intermediate doses (7.5\% and 25\%, \tableref{tab:d09}), discrepancy transfer underperformed both the MLEM-crossing heuristic and log–log interpolation across all four test cases by $0.29\text{–}0.42\text{ dB}$. 
Similarly, when applied to PET-DDS (\appendixref{app:extra}), the criterion selected a data-consistency weight half an order of magnitude too large, degrading PSNR at 2.5\% and 5\% doses.

\textbf{Diagnostic Cause.} Examining the discrepancy curves revealed why $\rho \approx1$ provides an ill-conditioned selection criterion for multi-sample diffusion estimators: for a 16-sample posterior mean, $\rho$ remains flat near unity across a broad plateau of data-consistency weights, rendering the crossing point ambiguous and sensitive to small estimation noise.

\section{Discussion}
Posterior averaging combined with retuning alters the samplers’ reconstruction accuracy and rankings because a single posterior sample carries the full sampling variance and incurs twice the minimum mean squared error (MMSE). Averaging reduces that penalty and makes longer, lower-bias trajectories competitive. At 2.5\% counts, LiSch tuning shifted from $T=5$ for one sample to $T=50$ for the mean.
The resulting hot-lesion asymmetry stems from how each sampler enforces data consistency. At $T=25$, PET-DDS's fixed quadratic penalty anchors updates to a denoised estimate from a lesion-free prior, whereas \lisch follows a monotonic MLEM log-likelihood schedule that preserves uptake consistent with the data. Cold lesions avoid this contrast degradation, possibly because reduced uptake is more compatible with the prior’s estimate of the surrounding tissue. Extending PET-DDS to \(T=50\) substantially improved hot-lesion recovery. At matched noise, TOST established equivalence to MLEM within $\pm0.05$ contrast recovery coefficient (CRC) at 5\% and 10\% counts.

That the supervised U-Net matches the PET-DDS mean’s PSNR is expected theoretically under squared error. The 16-sample posterior mean and an MSE-trained U-Net approximate the same conditional expectation \(\mathbb{E}[x\mid y]\),  though diffusion sampling requires $11\text{--}26\text{ s/slice}$ compared to $0.02\text{--}0.05\text{s/slice}$ for a single forward pass. The practical value of training the diffusion prior independently of the acquisition model lies instead in reusing the weights across count levels and scanner geometries without retraining. However, cross-scanner generalization remains to be tested, and discrepancy-based zero-shot dose transfer ($\rho \approx 1$) underperformed both the MLEM-crossing heuristic and log–log interpolation at the $7.5\%$ and $25\%$ count levels. 

Consequently, translating posterior-mean diffusion for PET image reconstruction into clinical workflows requires (1) evaluating and tuning the actual deployed multi-sample or antithetic estimator, (2) selecting operating points via matched-noise lesion contrast rather than global PSNR, and (3) validating uncertainty calibration locally within lesions rather than relying solely on brain-wide coverage.

% Limitation and caveat goes here.
All experiments here rely on 2D simulations of BrainWeb phantoms from a single piecewise-constant generator, making the PSNR gain over MAP-RDP an optimistic in-distribution benchmark rather than proof of generalization to heterogeneous clinical PET or distinct scanner architectures. The failure modes identified here, hot-lesion contrast loss under PSNR tuning and local lesion miscoverage under global conformal calibration, arise even in this idealized regime, establishing the need for pre-clinical checks.
A further methodological caveat bounds these results: hyper-parameters were tuned on a prior partially overlapping the held-out phantom (though the primary validation phantom remained strictly excluded and non-overlapping retraining barely shifted development accuracy).

Next steps are training and testing with heterogeneous anatomical phantoms and human brain PET scans across several tracers, and testing cross-scanner adaptability across 3D acquisitions and low-cost standalone brain PET geometries. Faster samplers and distilled few-step diffusion should also be evaluated with posterior averaging to determine whether they reduce runtime while preserving lesion contrast and uncertainty coverage.

% ================================================================ 6 Conclusion ================
\section{Conclusion}

% ========= Start from the exisiting problem, why we 
High-resolution MRI is frequently used to guide diffusion models for brain PET image reconstruction, yet dedicated, resource-constrained brain PET systems typically operate without MRI.
Here we investigate an MRI-free diffusion model trained solely on PET images for low-count reconstruction. Across count levels, single posterior samples fail to improve upon tuned classical iterative reconstruction, whereas multi-sample posterior averaging consistently outperforms classical baselines and matches a supervised method. However, high image quality metrics do not guarantee diagnostic reliability: hot-lesion preservation and pixel-wise uncertainty depend on the diffusion sampler, and naive transfer across count levels proves unreliable.

% and used as a prior for low count PET image reconstruction. 

% A single sample from an early-stopped MRI-free diffusion prior did not improve on tuned MLEM, but the mean of 16 samples was above
% tuned classical reconstruction on held-out phantoms, with a PSNR similar to a supervised U-Net.
% Whether unseen hot lesions were preserved depended on the sampler and its operating point; the estimator, a matched-noise lesion test and a test on images unlike the training data should come before the choice of sampler.

% % MRI-free diffusion priors can match supervised low-cont brain PET image reconstruction without paired data, provided they are developed as multi-sample means, validated for contrast and uncertainty on lesions at matched noise rather than brain-wide metrics alone and paired with reliable dose-adaptation heuristics when large scale training data are unavailable.

\clearpage  
% Acknowledgements, references, and appendix do not count toward the page limit (if any)
% Acknowledgments---Will not appear in anonymized version
\midlacknowledgments{This study was supported by the Windfall Foundation and by a New Frontiers Research Award from the Oppenheimer Memorial Trust. The authors have no relevant financial or non-financial interests to disclose. Computations were performed using facilities provided by the University of Cape Town’s ICTS High Performance Computing team: \url{https://hpc.uct.ac.za}}

\bibliography{references}

\appendix

% ================================================================ B Methods details ============
\FloatBarrier
\section{Method details, terms and frozen settings}
\label{app:methods}
% \tableref{tab:glossary} lists the method names and symbols.

% \input{tables/tab_glossary}

\paragraph{Formulas.} The activity $\x\in\mathbb{R}^n_{\ge0}$ produces counts $y_i\sim\text{Poisson}(\bar y_i)$ with
$\bar\y=\A\x+\bb$, where the system matrix $\A$ models projection, resolution, attenuation and efficiency, and $\bb$ is the expected
background. MLEM maximises the Poisson log-likelihood $\PLL(\x)=\sum_i[y_i\log\bar y_i-\bar y_i]$ by
$\x^{k+1}=\frac{\x^k}{\sens}\odot\A^\top\frac{\y}{\A\x^k+\bb}$, with sensitivity $\sens=\A^\top\mathbf{1}$. MAP-RDP maximises
$\PLL(\x)-\beta R(\x)$ with the relative difference penalty $R$ of \appendixref{app:impl}. With the variance-preserving SDE
\cite{song2021sde}, $\x_t\mid\x_0\sim\mathcal{N}(\gamma_t\x_0, \nu_t^2\mathbf{I})$ with $\nu_t^2=1-\gamma_t^2$; the network
$\sth(\x_t,t)$ learns the score $\nabla_{\x_t}\log p_t(\x_t)$ by minimising the denoising score-matching loss
$\mathbb{E}\|\nu_t\,\sth(\gamma_t\x_0+\nu_t\mathbf{z},t)+\mathbf{z}\|^2$, $\mathbf{z}\sim\mathcal{N}(\mathbf{0},\mathbf{I})$
\cite{vincent2011dsm}. Tweedie's formula gives the denoised estimate $\xh=(\x_t+\nu_t^2\sth(\x_t,t))/\gamma_t$.
The data-consistency step gives $\tilde\x_0$ using \equationref{eq:dds} for PET-DDS or \algorithmref{alg:lisch} for LiSch.
The DDIM-type step in \equationref{eq:impl-ddim} re-noises $\tilde\x_0$ with stochasticity $\eta$.

\paragraph{Sampling variance.}
For fixed data $\y$, let $q(\cdot\mid\y)$ be the sampler's output distribution with mean $\mu_q(\y)$ and covariance $C_q(\y)$.
For the mean $\bar\x_K$ of $K$ independent samples and a fixed reference image $\x^\star$, the expected squared error over sampler randomness is
\begin{equation}
    \label{eq:pm}
    \mathbb{E}\!\left[\|\bar\x_K-\x^\star\|_2^2\right]
    = \|\mu_q(\y)-\x^\star\|_2^2 + \frac{\operatorname{tr} C_q(\y)}{K}.
\end{equation}
For antithetic pairs, Gaussian symmetry preserves the marginal distribution of each sample.
The variance term for $K$ samples in independent pairs becomes $\big(\operatorname{tr} C_q(\y)+\operatorname{tr} C_q^{\pm}(\y)\big)/K$,
where $C_q^{\pm}(\y)$ is the within-pair cross-covariance. Pairing lowers variance at fixed $K$ when the trace of that cross-covariance is negative.

\paragraph{Interval calibration.}
For a multiplier $\kappa$, the interval half-width is $\kappa$ times the voxel's sample standard deviation.
The validation miscoverage $\hat R(\kappa)$ is the fraction of brain voxels whose reference activity falls outside the interval,
averaged first over noise realizations within each slice and then over slices.
We select the smallest $\kappa$ on a grid from 0.05 to 30 in steps of 0.01 that satisfies the conformal risk control rule \cite{angelopoulos2022crc}
\begin{equation}
    \label{eq:crc}
    \frac{N}{N+1}\hat R(\kappa)+\frac{1}{N+1}\le\alpha,
    \qquad N=20,\quad \alpha=0.1.
\end{equation}
This requires $\hat R(\kappa)\le0.055$ on the calibration slices.
These slices come from one activity map and also serve to select reconstruction settings.
We measure coverage empirically on the test sets.

\begin{algorithm2e}[htbp]
\caption{\lisch reconstruction as implemented (one measurement); the mean of $K$ runs the sampling (from $\x\sim\mathcal{N}$ on) $K$
times with one shared schedule and averages.
$P(\mathbf{u}) = \max(\mathbf{u},10^{-4})/\max(\sens,10^{-9})$ is the stabilised EM preconditioner; $c$ is the intensity scale of
\appendixref{app:impl}; network-unit images are multiplied by $c$ for every likelihood evaluation.}
\label{alg:lisch}
\DontPrintSemicolon
\KwIn{data $\y$, operator $\A$, background $\bb$, score network $\sth$, scale $c$; $\Nm$, $T$, $\delta$, $\eta$ (and $K$)}
$\mathbf{u}^0 \leftarrow c\,\mathbf{1}$\;
\For{$k = 0..\Nm-1$}{record $\PLL(\mathbf{u}^k)$; $\mathbf{u}^{k+1} \leftarrow \max\!\big(0, \mathbf{u}^k + P(\mathbf{u}^k)\odot\nabla\PLL(\mathbf{u}^k)\big)$ \tcp*{MLEM update}}
$\PLL^\star_{T..1} \leftarrow$ linear interpolation of $\{\PLL(\mathbf{u}^k)\}_{k=0}^{\Nm-1}$ onto $T$ steps\;
$\x \sim \mathcal{N}(\mathbf{0},\mathbf{I})$\;
\For{$t = T, \dots, 1$}{
  $\xh \leftarrow (\x + \nu_t^2 \sth(\x,t))/\gamma_t$ \tcp*{Tweedie}
  $\mathbf{u} \leftarrow c\,\max(0,\xh)$\;
  \While{$\PLL(\mathbf{u}) < \PLL^\star_t$}{
    $\mathbf{u}_{\mathrm{prev}}\leftarrow\mathbf{u}$\;
    $\mathbf{u}\leftarrow\max\!\big(0,\mathbf{u}+\delta P(\mathbf{u})\odot\nabla\PLL(\mathbf{u})\big)$\;
    \If{$\PLL(\mathbf{u})>\PLL^\star_t$}{
      $a\leftarrow(\PLL^\star_t-\PLL(\mathbf{u}_{\mathrm{prev}}))/(\PLL(\mathbf{u})-\PLL(\mathbf{u}_{\mathrm{prev}}))$\;
      $\mathbf{u}\leftarrow a\mathbf{u}+(1-a)\mathbf{u}_{\mathrm{prev}}$\;
      \textbf{break}\tcp*{target met approximately in image space}
    }
  }
  $\tilde\x_0\leftarrow\mathbf{u}/c$; $\x\leftarrow$ DDIM re-noising of $\tilde\x_0$ with the pre-consistency noise estimate (\equationref{eq:impl-ddim})\;
}
\KwOut{$\tilde\x_0$ of the last step}
\end{algorithm2e}

\paragraph{Networks.} All score networks are ADM U-Nets \cite{dhariwal2021adm} with about 40\,M parameters (64 base channels,
multipliers 1, 2, 2, 4, 4, three residual blocks per level, attention at 32, 16 and 8). We minimize the denoising score-matching loss
using Adam (batch 32, learning rate $10^{-4}$, exponential moving average of the weights with decay 0.999, one NVIDIA L40S).
Training uses 4569 slices for the 19-subject pilot, 4323 for the 18-subject prior and 3366 for the 14-subject prior.
For the two priors used in the comparisons, we select checkpoints by denoising loss on the 246 slices of phantom 54. Images are divided by
their mean over the positive support and multiplied by a random gain in $[0.5,1.5)$. The upstream training loader, which does not
shuffle, is kept for every prior. Augmentation: flips, small affine transforms and a tissue-contrast gamma. The \unet is a separate
residual U-Net (32, 64, 128, 256 channels, GroupNorm, residual on the mean-normalised input, output clamped at 0), one per dose, trained
on the 3366 slices of the 14-subject prior's training set with one noise realisation per slice (2.5\,\% data by binomial thinning of
the 5\,\% data, exact under the linear count model), a mean-squared-error loss on mean-normalised images, Adam (learning rate
$10^{-3}$, batch 32), learning-rate halving after 10 epochs without improvement, and early stopping after 30 epochs without improvement
of the early-stopping subject's loss (at most 500 epochs); nothing was tuned. The PET-DDS penalised-likelihood step uses 20 iterations
of one of two solvers (\appendixref{app:impl}).
Likelihood-gradient guidance \cite{chung2023dps} is not evaluated: it back-propagates through the network at every step, and $K$
times over for a posterior mean.

\paragraph{Tuning grids.} \tableref{tab:grids} lists every grid. \figureref{fig:grids} shows stage 1 of the \lisch grids. All diffusion grids were run with the 18-subject prior.
The frozen means use $\eta=1$ for LiSch and $\eta=0.1$ for PET-DDS. The PET-DDS value was fixed during tuning. The
PET-DDS mean at 5--50\,\% also switches the solver (gradient to MAP-EM) relative to the single sample, but at the single sample's
($\beta$, $T$) the two solvers differ by at most \misc{solverdiff}\dB on the validation set.

% Table tab:grids (\input by sections/B_method_details.tex); tabular written here.
\begin{table}[htbp]
\floatconts
  {tab:grids}
  {\caption{Exact tuning grids (validation set, 3 realisations, mean brain PSNR; ties within 0.05\dB to the faster or smaller
  setting). Stages run in the order listed, each at the previous stage's winner. Edge extensions: values added by the grid-edge rule
  as run; ``lower'' means the added value did not win.}}
  {\footnotesize\begin{tabular}{@{}p{0.19\linewidth}p{0.52\linewidth}p{0.22\linewidth}@{}}
  \toprule
  Method & Grid & Edge extensions \\
  \midrule
  MLEM & iterations 1--300 & -- \\
  MLEM, post-filtered & FWHM $\in\{0,2,4,6,8\}$\,mm $\times$ iterations 1--300; ties: smaller FWHM, then fewer iterations & none needed \\
  MAP-RDP & $\beta\in\{0.001, 0.003, \dots, 3\}$ (half-decades), $\gamma{=}2$ & none needed \\
  MAP-RDP, edge tuned & $\gamma\in\{0.5,1,2,4,8\}\times\beta\in\{0.001,0.003,\dots,10\}$; ties: $\gamma$ closest to 2, then smaller
    $\beta$ & $\gamma{=}16$ (lower) \\
  \lisch, one sample & (1) $\Nm\in\{5,10,15,21,40\}\times T\in\{10,25,50,100\}$, $\eta{=}0.1$; (2) $\eta\in\{0,0.5,1\}$ &
    $T{=}5$, then 2 (lower); $\Nm\in\{60,80,120\}$ at 50\,\% \\
  PET-DDS, one sample & (1) $\beta\in\{10^{-4},10^{-3},\dots,10^{3}\}$, $T{=}50$; (2) $\beta/\sqrt{10}$, $\beta\sqrt{10}$; (3)
    $T\in\{25,100\}$; each for both solvers & $T{=}10$ (lower) \\
  \lisch, mean & (1) $\Nm\in\{10,15,21,40,80\}\times T\in\{5,10,25,50,100\}$, $\eta{=}1$, $K{=}8$; (2) $\eta\in\{0.1,0.5\}$; (3)
    $K\in\{4,16\}$ & $\Nm{=}120$ at 50\,\% (lower) \\
  PET-DDS, mean & (1) $\beta\in\{b/10, b/\sqrt{10}, b, b\sqrt{10}, 10b\}$ ($b$: one-sample $\beta$) $\times T\in\{25,50,100\}\times$
    both solvers, $K{=}8$; (2) $K\in\{4,16\}$ & $T{=}10$ (lower) \\
  Filtered sample & FWHM $\in\{0,2,4,6,8,10,12\}$\,mm on the frozen single-sample output & none needed \\
  \unet & nothing tuned (fixed recipe) & -- \\
  \bottomrule
  \end{tabular}}
\end{table}

% Table tab:hparams (\input by sections/B_method_details.tex); tabular body regenerated by make_assets.py: generated/tab_hparams.tex.
\begin{table}[htbp]
\floatconts
  {tab:hparams}
  {\caption{Frozen per-dose hyperparameters, selected on the validation set and fixed before
  any test run. All \lisch configurations use $\delta{=}0.2$ and smallest diffusion time $\epsilon{=}10^{-4}$; PET-DDS uses 20
  penalised-likelihood iterations, $\eta{=}0.1$ and $\epsilon{=}0.1$; sampler seed 42. Solver: ``EM'' closed-form MAP-EM, ``grad.''
  preconditioned gradient iteration (\appendixref{app:impl}). The antithetic versions use the mean-of-16 settings with $K{=}8$.
  U-Net: one network per dose, fixed recipe (\sectionref{sec:models}).}}
  {\resizebox{\linewidth}{!}{\begin{tabular}{llcccc}
\toprule
Method & Parameters & 2.5\,\% & 5\,\% & 10\,\% & 50\,\% \\
\midrule
\multicolumn{6}{l}{\textsc{MRI-free}} \\
\quad MLEM & iterations & \hp{MLEM}{2.5}{iters} & \hp{MLEM}{5}{iters} & \hp{MLEM}{10}{iters} & \hp{MLEM}{50}{iters} \\
\quad MLEM, post-filtered & iterations, FWHM (mm) & \hp{MLEM-PF}{2.5}{iters}, \hp{MLEM-PF}{2.5}{fwhm} & \hp{MLEM-PF}{5}{iters}, \hp{MLEM-PF}{5}{fwhm} & \hp{MLEM-PF}{10}{iters}, \hp{MLEM-PF}{10}{fwhm} & \hp{MLEM-PF}{50}{iters}, \hp{MLEM-PF}{50}{fwhm} \\
\quad MAP-RDP & $\beta$ (1000 it.) & \hp{MAP-RDP}{2.5}{beta} & \hp{MAP-RDP}{5}{beta} & \hp{MAP-RDP}{10}{beta} & \hp{MAP-RDP}{50}{beta} \\
\quad MAP-RDP, edge tuned & $\beta$, $\gamma$ (1000 it.) & \hp{MAP-RDP-gamma}{2.5}{beta}, \hp{MAP-RDP-gamma}{2.5}{gamma} & \hp{MAP-RDP-gamma}{5}{beta}, \hp{MAP-RDP-gamma}{5}{gamma} & \hp{MAP-RDP-gamma}{10}{beta}, \hp{MAP-RDP-gamma}{10}{gamma} & \hp{MAP-RDP-gamma}{50}{beta}, \hp{MAP-RDP-gamma}{50}{gamma} \\
\quad U-Net & supervised, on tuned MLEM & own net & own net & own net & own net \\
\quad LiSch, one sample, filtered & FWHM (mm) on the sample & \hp{LiSch-U-PF}{2.5}{fwhm} & \hp{LiSch-U-PF}{5}{fwhm} & \hp{LiSch-U-PF}{10}{fwhm} & \hp{LiSch-U-PF}{50}{fwhm} \\
\quad PET-DDS, one sample & $\beta$, $T$, solver & \hp{DDS-U}{2.5}{beta}, \hp{DDS-U}{2.5}{T}, \hp{DDS-U}{2.5}{proj} & \hp{DDS-U}{5}{beta}, \hp{DDS-U}{5}{T}, \hp{DDS-U}{5}{proj} & \hp{DDS-U}{10}{beta}, \hp{DDS-U}{10}{T}, \hp{DDS-U}{10}{proj} & \hp{DDS-U}{50}{beta}, \hp{DDS-U}{50}{T}, \hp{DDS-U}{50}{proj} \\
\quad LiSch, one sample & $\Nm, T, \eta$ & \hp{LiSch-U}{2.5}{N}, \hp{LiSch-U}{2.5}{T}, \hp{LiSch-U}{2.5}{eta} & \hp{LiSch-U}{5}{N}, \hp{LiSch-U}{5}{T}, \hp{LiSch-U}{5}{eta} & \hp{LiSch-U}{10}{N}, \hp{LiSch-U}{10}{T}, \hp{LiSch-U}{10}{eta} & \hp{LiSch-U}{50}{N}, \hp{LiSch-U}{50}{T}, \hp{LiSch-U}{50}{eta} \\
\quad LiSch, mean of 16 & $\Nm, T, \eta, K$ & \hp{LiSch-PM}{2.5}{N}, \hp{LiSch-PM}{2.5}{T}, \hp{LiSch-PM}{2.5}{eta}, \hp{LiSch-PM}{2.5}{K} & \hp{LiSch-PM}{5}{N}, \hp{LiSch-PM}{5}{T}, \hp{LiSch-PM}{5}{eta}, \hp{LiSch-PM}{5}{K} & \hp{LiSch-PM}{10}{N}, \hp{LiSch-PM}{10}{T}, \hp{LiSch-PM}{10}{eta}, \hp{LiSch-PM}{10}{K} & \hp{LiSch-PM}{50}{N}, \hp{LiSch-PM}{50}{T}, \hp{LiSch-PM}{50}{eta}, \hp{LiSch-PM}{50}{K} \\
\quad PET-DDS, mean of 16 & $\beta$, $T$, solver, $K$ & \hp{DDS-PM}{2.5}{beta}, \hp{DDS-PM}{2.5}{T}, \hp{DDS-PM}{2.5}{proj}, \hp{DDS-PM}{2.5}{K} & \hp{DDS-PM}{5}{beta}, \hp{DDS-PM}{5}{T}, \hp{DDS-PM}{5}{proj}, \hp{DDS-PM}{5}{K} & \hp{DDS-PM}{10}{beta}, \hp{DDS-PM}{10}{T}, \hp{DDS-PM}{10}{proj}, \hp{DDS-PM}{10}{K} & \hp{DDS-PM}{50}{beta}, \hp{DDS-PM}{50}{T}, \hp{DDS-PM}{50}{proj}, \hp{DDS-PM}{50}{K} \\
\midrule
\multicolumn{6}{l}{\textsc{MRI-guided reference}} \\
\quad Bowsher-RDP & $\beta$, $k$ (1000 it.) & \hp{Bowsher-RDP}{2.5}{beta}, \hp{Bowsher-RDP}{2.5}{k} & \hp{Bowsher-RDP}{5}{beta}, \hp{Bowsher-RDP}{5}{k} & \hp{Bowsher-RDP}{10}{beta}, \hp{Bowsher-RDP}{10}{k} & \hp{Bowsher-RDP}{50}{beta}, \hp{Bowsher-RDP}{50}{k} \\
\quad PET-DDS, guided & $\beta$, $T$, solver & \hp{PET-DDS}{2.5}{beta}, \hp{PET-DDS}{2.5}{T}, \hp{PET-DDS}{2.5}{proj} & \hp{PET-DDS}{5}{beta}, \hp{PET-DDS}{5}{T}, \hp{PET-DDS}{5}{proj} & \hp{PET-DDS}{10}{beta}, \hp{PET-DDS}{10}{T}, \hp{PET-DDS}{10}{proj} & \hp{PET-DDS}{50}{beta}, \hp{PET-DDS}{50}{T}, \hp{PET-DDS}{50}{proj} \\
\quad LiSch, guided, original & $\Nm, T, w, \eta$ & \hp{REF}{all}{N}, \hp{REF}{all}{T}, \hp{REF}{all}{w}, \hp{REF}{all}{eta} & \hp{REF}{all}{N}, \hp{REF}{all}{T}, \hp{REF}{all}{w}, \hp{REF}{all}{eta} & \hp{REF}{all}{N}, \hp{REF}{all}{T}, \hp{REF}{all}{w}, \hp{REF}{all}{eta} & \hp{REF}{all}{N}, \hp{REF}{all}{T}, \hp{REF}{all}{w}, \hp{REF}{all}{eta} \\
\quad LiSch, guided, tuned & $\Nm, T, w, \eta$ & \hp{LiSch-T}{2.5}{N}, \hp{LiSch-T}{2.5}{T}, \hp{LiSch-T}{2.5}{w}, \hp{LiSch-T}{2.5}{eta} & \hp{LiSch-T}{5}{N}, \hp{LiSch-T}{5}{T}, \hp{LiSch-T}{5}{w}, \hp{LiSch-T}{5}{eta} & \hp{LiSch-T}{10}{N}, \hp{LiSch-T}{10}{T}, \hp{LiSch-T}{10}{w}, \hp{LiSch-T}{10}{eta} & \hp{LiSch-T}{50}{N}, \hp{LiSch-T}{50}{T}, \hp{LiSch-T}{50}{w}, \hp{LiSch-T}{50}{eta} \\
\bottomrule
\end{tabular}
}}
\end{table}

\FloatBarrier
\section{Additional results}
\label{app:extra}
\label{app:stats}

\paragraph{Priors.} \tableref{tab:priors} summarizes the training runs. The 18-subject prior's sample kernel inception distance to held-out slices is \kid{samples}{range}$\times10^{-3}$ (ImageNet features), with \kid{real}{range}$\times10^{-3}$ between two sets of held-out slices. The median nearest-training distance is \kid{INF-10}{nnsamples} over \kid{all}{nsamples} samples and \kid{INF-10}{nnreal} for reference held-out phantom slices. Across three training seeds of the 14-subject prior, the margins over MLEM vary by at most \seed{LiSch-PM}{margin}\dB for LiSch and \seed{DDS-PM}{margin}\dB for PET-DDS. The augmented prior won at one of three validation doses under the pre-specified rule, so we retained the 18-subject prior.

% Table tab:priors (\input by sections/C_additional_results.tex); tabular body regenerated by make_assets.py: generated/tab_priors.tex.
\begin{table}[htbp]
\floatconts
  {tab:priors}
  {\caption{Unconditional priors. Epoch: best / stopping epoch. DSM loss: denoising score-matching loss on the 80 clean validation
  slices. Ratio: relative to the guided network's unconditional branch (acceptance test: $\le$\gate{all}{tol}; the test also required
  brain-PET-like samples and an end-to-end run). NN dist.: median relative L2 distance from 16 samples to their nearest training
  slice (test: $>0.15$). Test: acceptance test. The guided network's MRI-conditional score reaches \gate{COND}{loss}.}}
  {\footnotesize\setlength{\tabcolsep}{4pt}\begin{tabular}{@{}p{0.22\linewidth}p{0.25\linewidth}ccccc@{}}
\toprule
Prior & Training recipe & Epoch & DSM loss & Ratio & NN dist. & Test \\
\midrule
\raggedright guided network, unconditional branch ($w{=}{-}1$) & \raggedright MRI input dropped in 10\,\% of samples; 2000 epochs, min.\ training loss & 1968 & \gate{CFG}{loss} & 1.00 & \gate{CFG}{nnmed} & reference \\
\raggedright no early stopping & \raggedright 2000 epochs, checkpoint at min.\ \emph{training} loss & -- & \gate{INF-09}{loss} & \gate{INF-09}{ratio} & \gate{INF-09}{nnmed} & \gate{INF-09}{pass} \\
\raggedright 18-subject prior & \raggedright early stopping on the held-out subject & \train{INF-10}{bestepoch} / \train{INF-10}{stopepoch} & \gate{INF-10}{loss} & \gate{INF-10}{ratio} & \gate{INF-10}{nnmed} & \gate{INF-10}{pass} \\
\raggedright augmented prior & \raggedright early stopping and augmentation & \train{INF-11}{bestepoch} / \train{INF-11}{stopepoch} & \gate{INF-11}{loss} & \gate{INF-11}{ratio} & \gate{INF-11}{nnmed} & \gate{INF-11}{pass} \\
\midrule
Real held-out slices & -- & -- & -- & -- & \gate{real}{nnmed} & -- \\
\bottomrule
\end{tabular}
}
\end{table}

\paragraph{Development subject.} \figureref{fig:dose} gives brain-mask scores and \figureref{fig:forest-psnr} the paired PSNR comparisons, next to the same comparisons on the held-out subjects. LiSch's mean improves on its filtered single sample in SSIM by \st{LiSch-PM-LiSch-U-PF}{range}{ssim} (claim at every dose). Using the ROI means in \figureref{fig:gm-bias}, the LiSch mean reduces absolute GM bias by 3.1--5.9 percentage points relative to MLEM and 1.6--3.3 relative to MAP-RDP across doses. The corresponding PET-DDS reductions are 2.3--4.9 and 0.6--2.7 percentage points. These effect ranges use differences of the plotted means.

\begin{figure}[tbp]
\floatconts
  {fig:dose}
  {\caption{Development brain-mask PSNR and SSIM (means over 80 slices). Both metrics use the in-mask reference activity range. Open markers and dashed lines show single samples, filled triangles show posterior means, and dash-dotted lines show post-filtered MLEM and MAP-RDP with its edge parameter tuned.}}
  {\includegraphics[width=\linewidth]{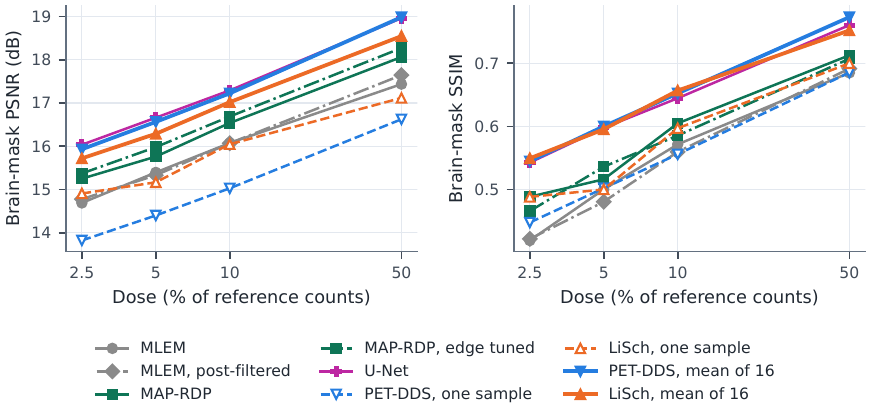}}
\end{figure}

\begin{figure}[tbp]
\floatconts
  {fig:forest-psnr}
  {\caption{Paired brain-mask PSNR differences $A-B$ (dB), one column per dose. Circles: development test set ($n=80$ slices), median difference with its 95\,\% bootstrap CI. Squares: four held-out subjects with frozen configurations, average of the subject medians with a two-stage bootstrap 95\,\% CI. Filled markers meet the statistical significance rule. $^\dagger$ marks exploratory comparisons, placed beside the marker it applies to; the exploratory development MAP-RDP comparison uses a separate Holm family across its four doses. A row without a circle or square was not tested on that set.}}
  {\includegraphics[width=\linewidth]{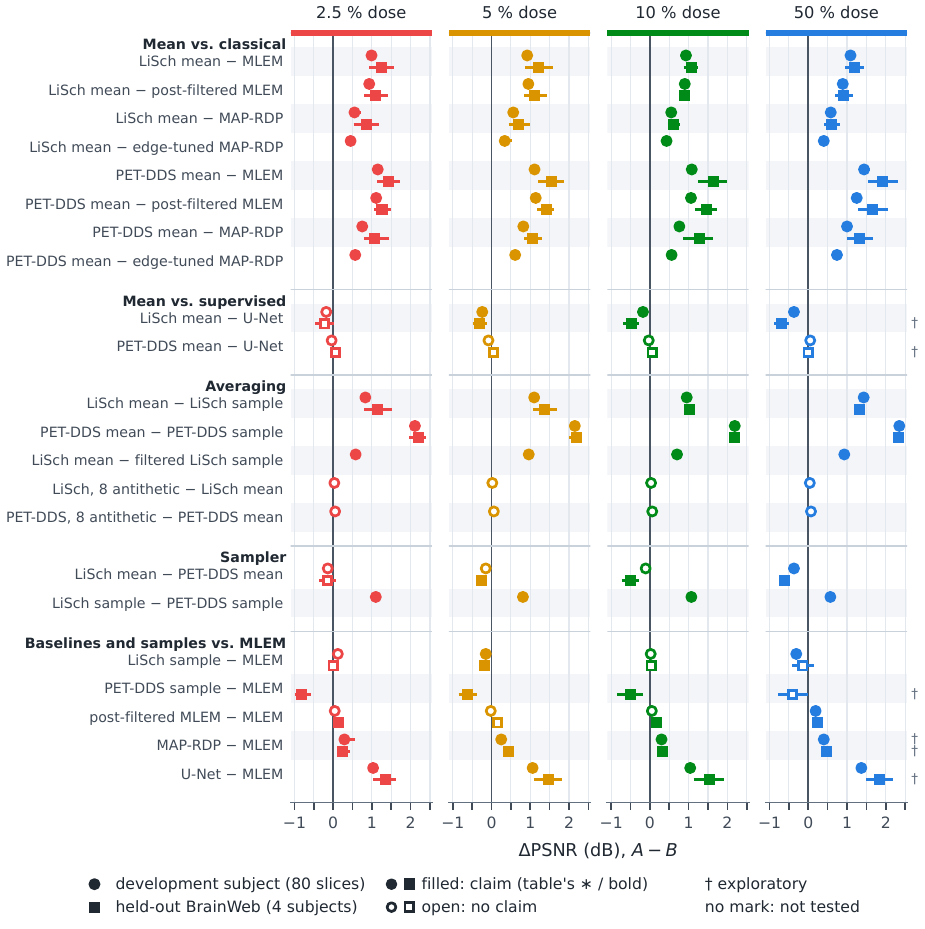}}
\end{figure}

\begin{figure}[tbp]
\floatconts
  {fig:gm-bias}
  {\caption{Grey-matter quantification on the development test set: GM and WM ROI-mean bias, GM noise (\%) and brain NRMSE, in pure 2\,mm GM / WM regions of the phantom. Thick lines show the posterior means.}}
  {\includegraphics[width=\linewidth]{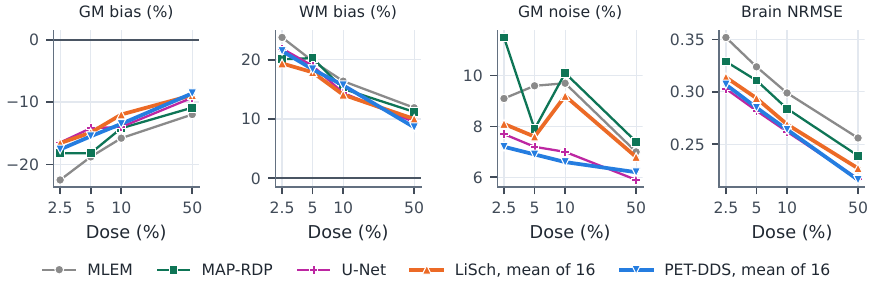}}
\end{figure}

\begin{figure}[tbp]
\floatconts
  {fig:grids}
  {\caption{Validation brain-mask PSNR (dB) for LiSch over the data-fit level $\Nm$ and step count $T$ in stage 1 of tuning. The top row uses one sample at $\eta{=}0.1$. The bottom row averages eight samples at $\eta{=}1$. Stage 2 selects $\eta{=}1$ for the frozen single-sample configuration (\tableref{tab:hparams}). Orange outlines mark the frozen $(\Nm,T)$, with ties within 0.05\,dB resolved in favor of the faster setting. Grey cells were unevaluated. Titles report tuned MLEM on the same data.}}
  {\includegraphics[width=\linewidth]{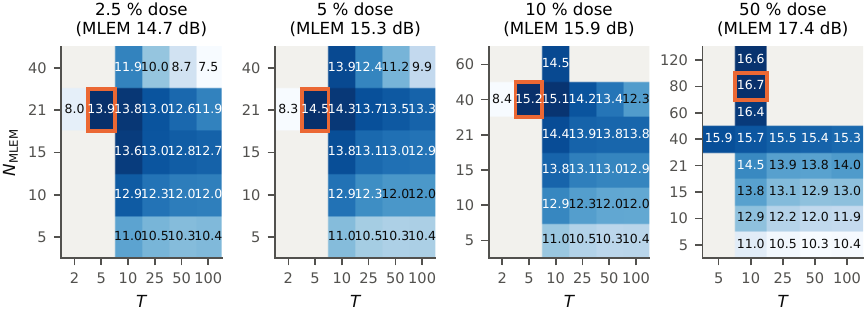}\\[2pt]
   \includegraphics[width=\linewidth]{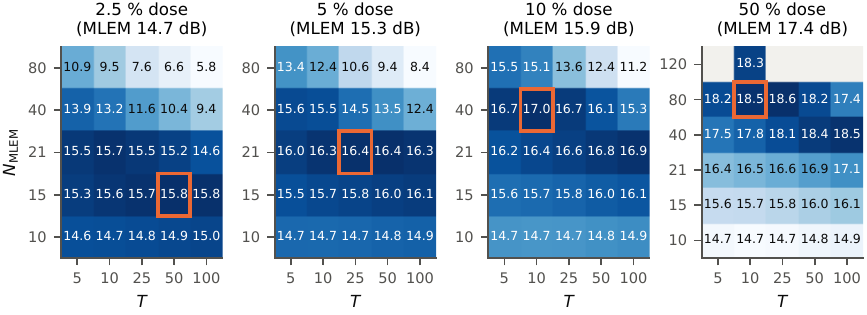}}
\end{figure}

\paragraph{Timing.} All listed timings are synchronized L40S wall-clock times on the 80 development hot-lesion slices at 2.5, 5 and 10\,\%. Each elapsed batch time is divided by ten noise realizations. The U-Net timer includes the MLEM reconstruction followed by denoising. The MAP-RDP timer starts with its stored OSEM image, and the diffusion timer uses the stored OSEM image for intensity scaling. These records exclude input loading and final metric evaluation. MAP-RDP takes \les{MAP-RDP}{all}{runtime}\,s, MLEM with the U-Net takes \les{MLEM-UNet}{all}{runtime}\,s, and the 16-sample PET-DDS mean at $T{=}50$ takes \les{DDS-PM-T50}{all}{runtime}\,s. GPU sharing varied across runs. The LiSch and $T{=}25$ PET-DDS timings in \sectionref{sec:res-why} use dedicated-GPU runs.

\paragraph{Lesions.} \tableref{tab:lesion} gives development contrast and noise, \figureref{fig:forest-lesion} the matched-noise differences on both test sets, and \figureref{fig:qual-lesion} shows an example. For the PET-DDS mean at $T{=}25$, matched-noise deficits relative to MLEM are \gtwo{DDS-PM}{2.5}{med}, \gtwo{DDS-PM}{5}{med} and \gtwo{DDS-PM}{10}{med} at the three doses. Discrepancy-stopped refinement runs at most 100 EM iterations per scan, with zero if the initial ratio is already $\le1$. The refined mean has deficits of \deight{2.5}{dcrc}, \deight{5}{dcrc} and \deight{10}{dcrc}. The change in matched-noise residual did not meet the claim rule at any dose.

At $T{=}50$ the PET-DDS mean's matched-noise differences are \tb{L09}{subject04@DDS-PM-T50DCRC-vs-MLEM@2.5}{med}, \tb{L09}{subject04@DDS-PM-T50DCRC-vs-MLEM@5}{med} and \tb{L09}{subject04@DDS-PM-T50DCRC-vs-MLEM@10}{med} on the development subject and \tb{L09}{INF-14subjects@DDS-PM-T50DCRC-vs-MLEM@2.5}{med}, \tb{L09}{INF-14subjects@DDS-PM-T50DCRC-vs-MLEM@5}{med} and \tb{L09}{INF-14subjects@DDS-PM-T50DCRC-vs-MLEM@10}{med} on the held-out subjects at 2.5, 5 and 10\,\%. Both sets meet the $\pm0.05$ equivalence rule at 5 and 10\,\%. In the exploratory size analysis, hot-lesion deficits at $T{=}25$ for lesions under 18\,mm are \tb{L07S}{newsubjects@DCRClhotsmall18mm@DDS-PM@2.5}{est}, \tb{L07S}{newsubjects@DCRClhotsmall18mm@DDS-PM@5}{est} and \tb{L07S}{newsubjects@DCRClhotsmall18mm@DDS-PM@10}{est}, compared with \tb{L07S}{newsubjects@DCRClhotlarge18mm@DDS-PM@2.5}{est}, \tb{L07S}{newsubjects@DCRClhotlarge18mm@DDS-PM@5}{est} and \tb{L07S}{newsubjects@DCRClhotlarge18mm@DDS-PM@10}{est} for larger lesions. The exploratory U-Net comparisons in \figureref{fig:forest-lesion}(a) show losses relative to MLEM at every dose. LiSch leads the U-Net at every dose, and PET-DDS trails it at 2.5--10\,\%.

% Table tab:lesion (\input by sections/C_additional_results.tex); tabular body regenerated by make_assets.py: generated/tab_lesion.tex.
\begin{table}[htbp]
\floatconts
  {tab:lesion}
  {\caption{Hot lesions on the development test set (64 slices with a scored lesion, 10 realizations): mean CRC and BGV. Matched-noise differences from MLEM are in \figureref{fig:forest-lesion}(b), and held-out lesion contrasts in \figureref{fig:forest-lesion}(a).}}
  {\resizebox{\linewidth}{!}{\begin{tabular}{lcccccc}
\toprule
& \multicolumn{2}{c}{2.5\,\%} & \multicolumn{2}{c}{5\,\%} & \multicolumn{2}{c}{10\,\%} \\
\cmidrule(lr){2-3} \cmidrule(lr){4-5} \cmidrule(lr){6-7}
Method & CRC & BGV & CRC & BGV & CRC & BGV \\
\midrule
\multicolumn{7}{l}{\textsc{MRI-free}} \\
\quad OSEM & 0.890 & 0.268 & 0.897 & 0.190 & 0.896 & 0.133 \\
\quad MLEM & 0.714 & 0.131 & 0.843 & 0.140 & 0.909 & 0.141 \\
\quad MLEM, post-filtered & 0.743 & 0.123 & 0.796 & 0.117 & 0.870 & 0.122 \\
\quad MAP-RDP & 0.843 & 0.217 & 0.844 & 0.149 & 0.919 & 0.194 \\
\quad MAP-RDP, edge tuned & 0.794 & 0.178 & 0.867 & 0.182 & 0.900 & 0.172 \\
\quad U-Net & 0.750 & 0.194 & 0.820 & 0.180 & 0.891 & 0.167 \\
\quad PET-DDS, one sample & 0.559 & 0.408 & 0.675 & 0.357 & 0.806 & 0.333 \\
\quad LiSch, one sample & 0.763 & 0.214 & 0.744 & 0.183 & 0.906 & 0.194 \\
\quad LiSch, one sample, filtered & 0.722 & 0.159 & 0.704 & 0.133 & 0.848 & 0.134 \\
\quad LiSch, mean of 16 & 0.722 & 0.141 & 0.828 & 0.129 & 0.935 & 0.140 \\
\quad PET-DDS, mean of 16 & 0.555 & 0.195 & 0.689 & 0.180 & 0.806 & 0.161 \\
\quad LiSch, 8 antithetic & 0.721 & 0.138 & 0.827 & 0.125 & 0.935 & 0.137 \\
\quad PET-DDS, 8 antithetic & 0.556 & 0.194 & 0.689 & 0.178 & 0.806 & 0.158 \\
\bottomrule
\end{tabular}
}}
\end{table}

\begin{figure}[tbp]
\floatconts
  {fig:forest-lesion}
  {\caption{Matched-noise lesion contrast differences (CRC), one column per dose. (a) Held-out tests: estimates average the four subject medians, with two-stage bootstrap 95\,\% CIs, 90\,\% intervals for hot-lesion equivalence (L2, grey band at $\pm0.05$) and one-sided 95\,\% lower bounds for cold-lesion non-inferiority (C2, dashed line at $-0.05$). Filled markers mark a test that holds at that dose after Holm correction over doses. Overall support requires three of four hot-lesion doses or two of three cold-lesion doses; cold lesions were evaluated at 2.5--10\,\%. The $^\dagger$ U-Net comparisons use the held-out PSNR claim rule applied to CRC differences and are exploratory, with unadjusted claims. (b) Development hot lesions (64 slices with a scored lesion, 10 realizations): median paired difference from MLEM with its 95\,\% bootstrap CI. Filled markers are claims, Holm-adjusted for the pre-specified rows and unadjusted for $^\dagger$ rows. There are no development lesion runs at 50\,\%.}}
  {\includegraphics[width=\linewidth]{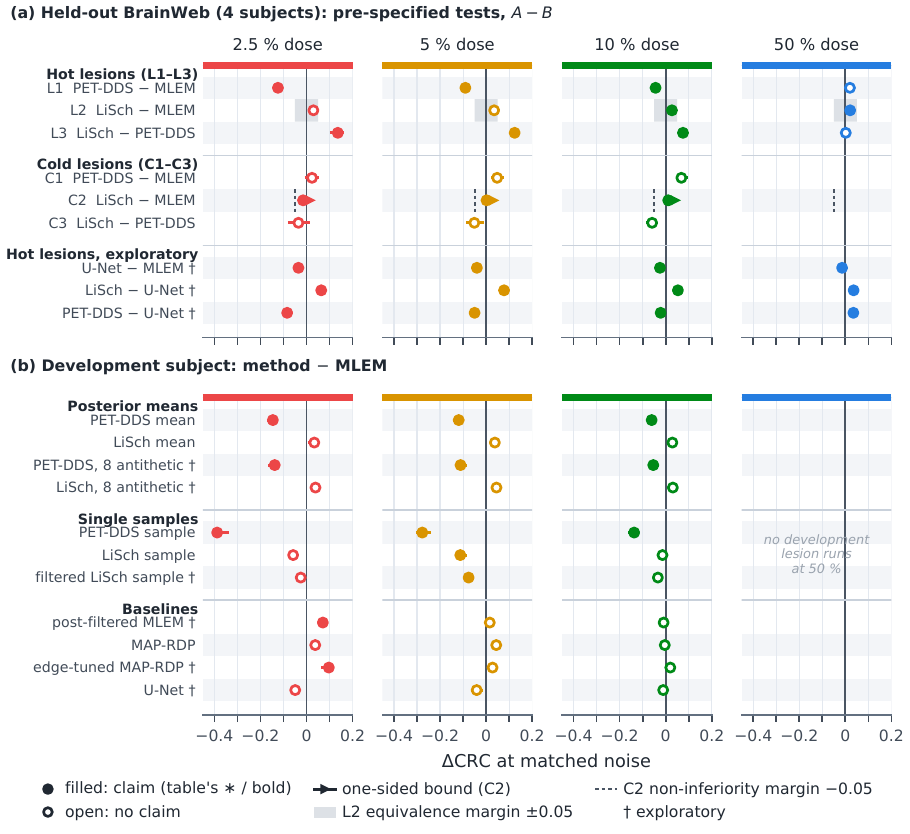}}
\end{figure}

\begin{figure}[tbp]
\floatconts
  {fig:qual-lesion}
  {\caption{Development hot-lesion slice \misc{lesionslice}, selected by median LiSch mean CRC at 5\,\%. Images and spread maps show realization 0 inside the brain mask. Cyan outlines mark scored lesions within the mask. Insets show CRC on the displayed reconstruction. Spread is the voxelwise standard deviation across 16 samples, scaled by the same in-mask reference percentile as activity. Orientation follows \figureref{fig:qual}.}}
  {\includegraphics[width=\linewidth]{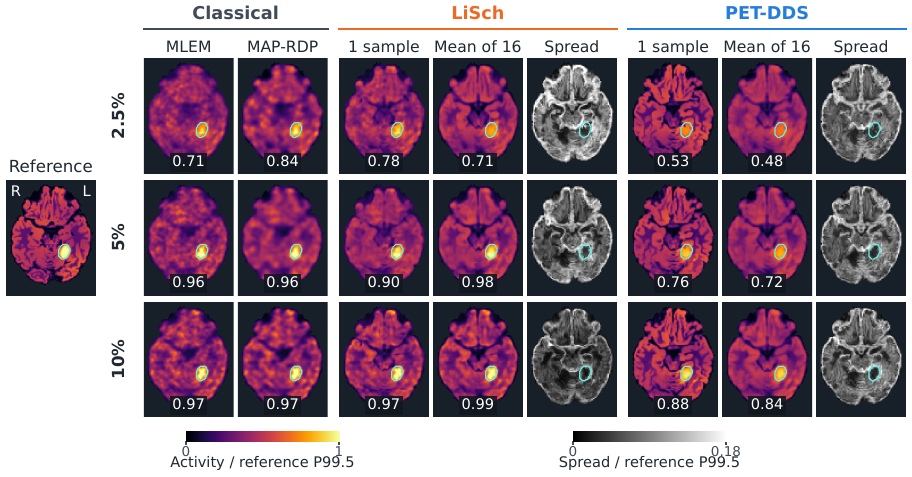}}
\end{figure}

\paragraph{Uncertainty.} On the development subject, calibration reduces LiSch's brain miscoverage to \unc{LiSch-PM}{50}{conf}--\unc{LiSch-PM}{2.5}{conf} and PET-DDS's to \unc{DDS-PM}{50}{conf}--\unc{DDS-PM}{2.5}{conf} (\figureref{fig:uncertainty}, top row). The spread ranks lesion voxels above background with AUC \tb{L08}{LiSch-PM@all}{aucsrange} for LiSch and \tb{L08}{DDS-PM@all}{aucsrange} for PET-DDS. Calibrating on validation lesions reduces development-subject lesion miscoverage to at most \tb{L08}{LiSch-PM@2.5}{lesmisles} for LiSch, with \tb{L08}{LiSch-PM@10}{widthratio}--\tb{L08}{LiSch-PM@2.5}{widthratio}$\times$ wider intervals. PET-DDS's lesion miscoverage remains \tb{L08}{DDS-PM@2.5}{lesmisles} at 2.5\,\%. On held-out subjects, PET-DDS's mean at the longer-chain setting also reduces lesion miscoverage at 5\,\% from \tb{L10}{DDS-PM@5}{lesmean} to \tb{L10}{DDS-PM-T50@5}{lesmean} (\figureref{fig:uncertainty}, bottom row).

\begin{figure}[tbp]
\floatconts
  {fig:uncertainty}
  {\caption{Uncertainty of the posterior means on the development subject (top; brain 80 slices, lesion set 64 slices) and, with the 14-subject prior, on the four held-out subjects (bottom). $\hat\kappa$: interval scaling factor calibrated on the validation set per method and dose ($\alpha{=}0.1$, \equationref{eq:crc}). Brain miscoverage: fraction of brain voxels whose reference lies outside $\mu\pm\hat\kappa\sigma$ (solid) or, on the development subject, the uncalibrated Gaussian $\mu\pm1.645\sigma$ (dotted). Small dots are the held-out subjects 05, 18, 42 and 45. Lesion miscoverage uses the same $\hat\kappa$ on the hot-lesion set, and the spread ratio divides sample spread in lesions by background spread. Half-width: mean of $\hat\kappa\sigma$ over the brain divided by the mean reference activity. Stars: the secondary PET-DDS mean at $T{=}50$ with its own $\hat\kappa$ (lesion set only). There are no development lesion runs at 50\,\%.}}
  {\includegraphics[width=\linewidth]{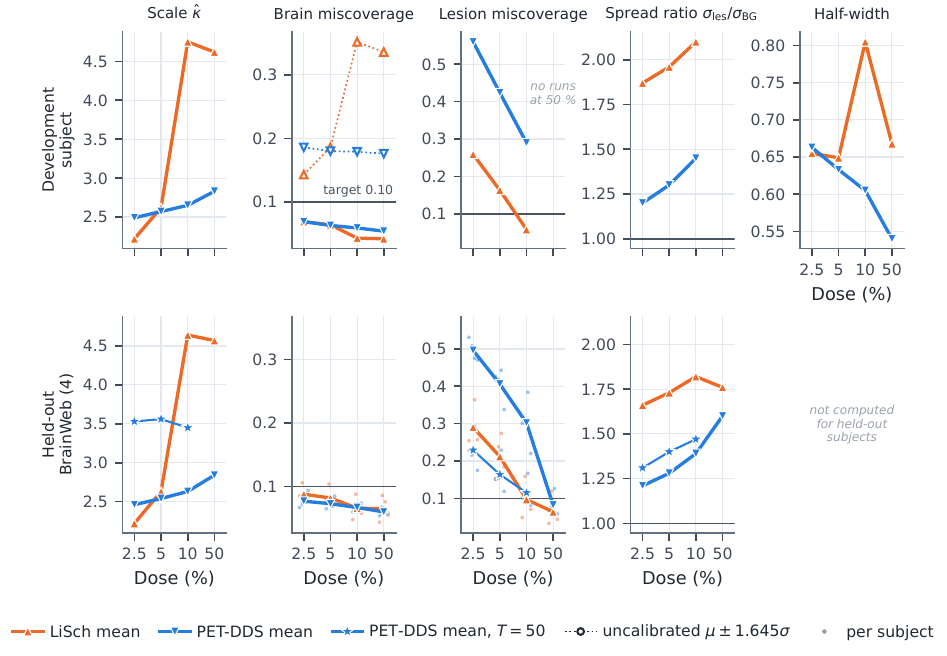}}
\end{figure}

\paragraph{Data-fit level.} \tableref{tab:transfer} and \tableref{tab:d09} give the dose-transfer results. Transfer's median paired gains over copying the reference level are \dt{2.5}{vscopy}\dB at 2.5\,\% and \dt{50}{vscopy}\dB at 50\,\%. At 5\,\%, the comparison is \dt{5}{vscopyv}. At 2.5\,\%, transfer trails per-dose tuning by a signed effect of \dt{2.5}{vstuned}\dB. For PET-DDS at the reference $T{=}25$, the PSNR optimum lies slightly below $\rho{=}1$. The discrepancy rule picks a $\beta$ half a decade larger and lowers validation brain PSNR at 2.5 and 5\,\%. A per-scan LiSch endpoint at $\rho{=}1$ also trails per-dose tuning at 2.5\,\% on validation, where the crossing varies widely between scans.

% Table tab:transfer (\input by sections/C_additional_results.tex); tabular body regenerated by make_assets.py: generated/tab_transfer.tex.
\begin{table}[htbp]
\floatconts
  {tab:transfer}
  {\caption{Dose transfer of the LiSch mean on the development test set ($n=80$ slices, $K{=}16$). The reference dose (10\,\%) supplies $T{=}\dt{2.5}{T}$. Transfer selects $\Nm$ by the posterior mean discrepancy on target-dose validation scans. Copy reuses the reference dose's $\Nm$. Tuned denotes the per-dose settings (\tableref{tab:hparams}), with $^{=}$ marking the same configuration as transfer. The last columns give median paired brain-mask PSNR differences with 95\,\% CIs. $^\ast$ marks the development claim rule with Holm adjustment within each comparison family.}}
  {\resizebox{\linewidth}{!}{\begin{tabular}{lccccccccc}
\toprule
 & \multicolumn{3}{c}{$\Nm$} & \multicolumn{4}{c}{Brain PSNR (dB), mean} & \multicolumn{2}{c}{median paired difference} \\
\cmidrule(lr){2-4} \cmidrule(lr){5-8}
Dose & transfer & copy & tuned & transfer & copy & tuned & MLEM & transfer $-$ copy & transfer $-$ MLEM \\
\midrule
2.5\,\% & 15 & 40 & 15 ($T{=}50$) & 15.39 & 14.42 & 15.72 & 14.69 & +1.25$^{\ast}$\,{\scriptsize [+1.00, +1.39]} & +0.74$^{\ast}$\,{\scriptsize [+0.70, +0.78]} \\
5\,\% & 21 & 40 & 21 ($T{=}25$) & 16.09 & 16.15 & 16.29 & 15.40 & +0.11\,{\scriptsize [$-$0.05, +0.18]} & +0.78$^{\ast}$\,{\scriptsize [+0.66, +0.85]} \\
50\,\% & 80 & 40 & 80 ($T{=}10$) & 18.55 & 17.49 & 18.55$^{=}$ & 17.44 & +0.93$^{\ast}$\,{\scriptsize [+0.90, +1.05]} & +1.09$^{\ast}$\,{\scriptsize [+1.02, +1.12]} \\
\bottomrule
\end{tabular}
}}
\end{table}

% Table tab:d09 (\input by sections/C_additional_results.tex); tabular body regenerated by make_assets.py: generated/tab_d09.tex.
\begin{table}[htbp]
\floatconts
  {tab:d09}
  {\caption{Data-fit selection at 7.5 and 25\,\% ($T{=}10$ from the reference dose). The top block gives mean brain-mask PSNR on 80 development test slices for four rules fixed in advance. At 25\,\% copying and transfer select the same level. The lower block gives paired median differences with 95\,\% bootstrap CIs. $^\ast$ marks the development claim rule, with Holm correction across the four comparisons.}}
  {\centering\small\begin{tabular}{lcccc}
\toprule
 & \multicolumn{2}{c}{7.5\,\%} & \multicolumn{2}{c}{25\,\%} \\
\cmidrule(lr){2-3} \cmidrule(lr){4-5}
Choice of $\Nm$ & $\Nm$ & PSNR$_\Omega$ (dB) & $\Nm$ & PSNR$_\Omega$ (dB) \\
\midrule
discrepancy of the posterior mean (transfer) & \dnine{7.5}{transfer}{N} & \dnine{7.5}{transfer}{psnr} & \dnine{25}{transfer}{N} & \dnine{25}{transfer}{psnr} \\
MLEM plug-in discrepancy crossing & \dnine{7.5}{plugin}{N} & \dnine{7.5}{plugin}{psnr} & \dnine{25}{plugin}{N} & \dnine{25}{plugin}{psnr} \\
log-log interpolation of validated levels & \dnine{7.5}{countfit}{N} & \dnine{7.5}{countfit}{psnr} & \dnine{25}{countfit}{N} & \dnine{25}{countfit}{psnr} \\
copy of the 10\,\% level & \dnine{7.5}{copy}{N} & \dnine{7.5}{copy}{psnr} & \dnine{25}{copy}{N} & = transfer \\
\midrule
\multicolumn{5}{@{}l}{\textit{Median paired $\Delta$PSNR$_\Omega$ (dB), 95\,\% CI}} \\
Transfer $-$ MLEM plug-in & \multicolumn{2}{c}{$-$0.37$^\ast$\,{\scriptsize [$-$0.44, $-$0.35]}} & \multicolumn{2}{c}{$-$0.29$^\ast$\,{\scriptsize [$-$0.33, $-$0.27]}} \\
Transfer $-$ log--log count fit & \multicolumn{2}{c}{$-$0.42$^\ast$\,{\scriptsize [$-$0.49, $-$0.39]}} & \multicolumn{2}{c}{$-$0.42$^\ast$\,{\scriptsize [$-$0.45, $-$0.37]}} \\
\bottomrule
\end{tabular}
}
\end{table}

% \paragraph{Whole-image readout.} Whole-image summary metrics are given in \tableref{tab:whole}.
% Bodies regenerated by make_assets.py.
\begin{table}[tbp]
\floatconts
  {tab:whole}
  {\caption{Supplementary whole-image metrics on the four held-out BrainWeb subjects. PSNR, SSIM and NRMSE use all voxels in each slice, including the background. PSNR and SSIM use the whole reference range. This reporting analysis was selected after inspecting the results. The primary brain-mask results are in \tableref{tab:abs}.}}
  {\centering\resizebox{\linewidth}{!}{\footnotesize\setlength{\tabcolsep}{3pt}\begin{tabular}{lcccccccccccc}
\toprule
 & \multicolumn{3}{c}{2.5\,\%} & \multicolumn{3}{c}{5\,\%} & \multicolumn{3}{c}{10\,\%} & \multicolumn{3}{c}{50\,\%} \\
\cmidrule(lr){2-4}\cmidrule(lr){5-7}\cmidrule(lr){8-10}\cmidrule(lr){11-13}
Method & PSNR\,$\uparrow$ & SSIM\,$\uparrow$ & NRMSE\,$\downarrow$ & PSNR\,$\uparrow$ & SSIM\,$\uparrow$ & NRMSE\,$\downarrow$ & PSNR\,$\uparrow$ & SSIM\,$\uparrow$ & NRMSE\,$\downarrow$ & PSNR\,$\uparrow$ & SSIM\,$\uparrow$ & NRMSE\,$\downarrow$ \\
\midrule
\multicolumn{13}{l}{\textsc{Classical}} \\
MLEM & 21.30 & 0.740 & 0.302 & 22.01 & 0.787 & 0.278 & 22.69 & 0.819 & 0.257 & 24.26 & 0.868 & 0.215 \\
MLEM, post-filtered & 21.42 & 0.749 & 0.298 & 22.05 & 0.779 & 0.278 & 22.84 & 0.817 & 0.253 & 24.51 & 0.867 & 0.209 \\
MAP-RDP & 21.55 & 0.767 & 0.293 & 22.50 & 0.805 & 0.263 & 22.96 & 0.830 & 0.249 & 24.75 & 0.879 & 0.203 \\
\midrule
\multicolumn{13}{l}{\textsc{Supervised, paired training data}} \\
U-Net & \textbf{22.85} & 0.821 & \textbf{0.255} & \textbf{23.61} & 0.845 & \textbf{0.233} & \textbf{24.33} & 0.859 & \textbf{0.215} & \textbf{26.16} & 0.900 & \textbf{0.174} \\
\midrule
\multicolumn{13}{l}{\textsc{Diffusion: LiSch}} \\
one sample & 21.41 & 0.783 & 0.298 & 21.86 & 0.793 & 0.284 & 22.76 & 0.833 & 0.256 & 24.20 & 0.880 & 0.218 \\
mean of 16 & 22.64 & 0.818 & 0.260 & 23.32 & 0.841 & 0.241 & 23.84 & 0.859 & 0.226 & 25.54 & 0.897 & 0.186 \\
\midrule
\multicolumn{13}{l}{\textsc{Diffusion: PET-DDS}} \\
one sample & 20.65 & 0.795 & 0.327 & 21.39 & 0.817 & 0.301 & 22.16 & 0.838 & 0.276 & 23.77 & 0.879 & 0.230 \\
mean of 16 & 22.74 & \textbf{0.830} & 0.258 & 23.51 & \textbf{0.851} & 0.236 & 24.29 & \textbf{0.870} & \textbf{0.215} & 26.06 & \textbf{0.907} & 0.176 \\
\bottomrule
\multicolumn{13}{l}{\scriptsize Std over slices, range over methods and doses: PSNR 2.92--3.57\,dB, SSIM 0.032--0.083, NRMSE 0.034--0.061.} \\
\end{tabular}
}}
\end{table}

\FloatBarrier
\section{Implementation details and deviations}
\label{app:impl}
\paragraph{Projector and reproducibility.} The projector re-implements the original 2D forward model on the \texttt{parallelproj} library,
version 1.10.2 \cite{schramm2024parallelproj} (adjoint test $6\times10^{-8}$; stored OSEM reproduced to $10^{-6}$). Each run is launched
from a committed code snapshot and stores configuration, commit, seed, environment, per-slice metrics and automatic sanity checks. All
tables and figures are regenerated from the stored runs.

\paragraph{Simulation and count level.} The ring has 415 radial bins and 272 views. As in the original set-up, the noise-free sinogram
of a slice is scaled so that the expected number of true coincidences per mm$^3$ of emitting volume equals the dose value $d$; the
emitting volume is the number of positive 2\,mm voxels times 8\,mm$^3$, so an emitting voxel contributes $8d$ expected trues on average,
and we write $d$ as $d$\,\% of a reference level of 100. A constant contamination equal to the mean of the scaled true sinogram is added
to every bin, so it has the same expected total as the trues (half of all expected counts), and Poisson noise is drawn.

\paragraph{Diffusion schedule and sampler.} $\gamma_t = \exp(-\tfrac14 t^2(b_{\max}-b_{\min}) - \tfrac12 t b_{\min})$ with $b_{\min}=0.1$
and $b_{\max}=20$. The sampler starts from standard Gaussian noise and uses $T$ equally spaced times from 1 down to $\epsilon$.
The DDIM-type update uses the data-corrected image $\tilde\x_0$ to move from $t$ to the next time $t'$.
\begin{equation}\label{eq:impl-ddim}
\x_{t'} = \gamma_{t'}\tilde\x_0 + \nu_{t'}\Big(\sqrt{1-\eta^2 c_t}\,\hat{\boldsymbol\epsilon} + \eta\sqrt{c_t}\,\mathbf{z}\Big).
\end{equation}
The noise estimate $\hat{\boldsymbol\epsilon}=-\nu_t\,\sth(\x_t,t)$ comes from the score before the data-consistency step.
Here $c_t=(1-\gamma_t^2/\gamma_{t'}^2)/\nu_t^2\in[0,1]$ and $\mathbf{z}$ is standard Gaussian noise.
The parameter $\eta$ controls stochasticity, from DDIM at $\eta=0$ to a DDPM-like step at $\eta=1$.

\paragraph{Intensity scaling.} The score networks work on images normalised by their mean activity. At reconstruction the scale is
$c = \sum_j x^\text{OSEM}_j / |\{j : x^\text{OSEM}_j > 0.01 \max_k x^\text{OSEM}_k\}|$: the sum over the whole stored one-iteration
OSEM image divided by the number of its voxels above 1\,\% of its maximum, approximately its mean over the emitting voxels. A
network-unit image $\x'$ corresponds to $c\,\x'$ in measurement units; data-consistency steps and $\beta$ act in measurement units.

\paragraph{\lisch schedule.} The $\Nm$ log-likelihoods from \algorithmref{alg:lisch} are placed on an evenly spaced grid in $[0,1]$.
Linear interpolation at $T$ equally spaced positions gives the targets $\PLL^\star_T,\dots,\PLL^\star_1$. An estimate
already above its target is not moved. When an ascent step overshoots the target, from $\x_\text{prev}$ with $\PLL(\x_\text{prev}) < \PLL^\star_t$ to $\x_\text{new}$ with $\PLL(\x_\text{new}) >
\PLL^\star_t$, the output is the interpolation $\alpha\x_\text{new} + (1-\alpha)\x_\text{prev}$ with $\alpha = (\PLL^\star_t -
\PLL(\x_\text{prev}))/(\PLL(\x_\text{new}) - \PLL(\x_\text{prev}))$. This interpolation is linear in the image, not in the
log-likelihood, so the target is met only approximately.

\paragraph{PET-DDS solvers.} Both solvers approximate \equationref{eq:dds} with 20 iterations initialized at $\hat\x=c\,\xh^{+}$.
In MAP-EM (``EM''), each iteration computes the MLEM update $\x^\text{EM} = \x \odot (1 + \nabla\PLL(\x)/\sens)$ and
then, per voxel, the positive root of
\begin{equation}\label{eq:mapem}
\beta x^2 + (s - \beta\hat x)\,x - s\,x^\text{EM} = 0,
\qquad x = \frac{2 s x^\text{EM}}{b + \sqrt{b^2 + 4\beta s x^\text{EM}}} \;\; (b = s - \beta\hat x > 0),
\end{equation}
and $x = (\sqrt{b^2+4\beta s x^\text{EM}} - b)/(2\beta)$ otherwise (the two forms avoid cancellation). \emph{Gradient} (``grad.''):
$\x \leftarrow \max\big(10^{-9},\ \x + \tfrac{\x}{\sens} \odot (\nabla\PLL(\x) + \beta(\hat\x - \x))\big)$. The original solver is
unstable once $\beta x/s > 2$; we added the MAP-EM solver and keep the better of the two per dose (MAP-EM won at every dose for the
PET-DDS mean), which can only strengthen PET-DDS.

\paragraph{RDP.} MAP-RDP maximises $\PLL(\x) - \beta R(\x)$ with
$R(\x) = \sum_j \sum_{k\in\mathcal{N}_j} \frac{(x_j - x_k)^2}{x_j + x_k + \gamma |x_j - x_k|}$ over the 8-neighbourhood $\mathcal{N}_j$
(Bowsher-RDP: the same terms weighted by MRI-derived neighbour weights). $\gamma{=}2$ is the original penalty; the edge-tuned version
sets $\gamma{=}$\hp{MAP-RDP-gamma}{2.5}{gamma}, \hp{MAP-RDP-gamma}{5}{gamma}, \hp{MAP-RDP-gamma}{10}{gamma},
\hp{MAP-RDP-gamma}{50}{gamma} at 2.5, 5, 10, 50\,\%, and a larger $\gamma$ penalises large differences, such as edges, less. The
original preconditioner $1/(\sens/\x - \beta\,\text{curvature})$ becomes non-positive for $\beta \gtrsim 0.3$; we use
$1/(\sens/\x + \beta\,\text{curvature})$.

\paragraph{Poisson discrepancy.} For predicted counts $\bar\y$ from an MLEM iterate or a posterior mean, the Poisson deviance $D$ and discrepancy ratio $\rho$ are
\begin{equation}\label{eq:deviance}
D(\y,\bar\y)=2\sum_i\left[y_i\log\frac{y_i}{\bar y_i}-y_i+\bar y_i\right],
\qquad \rho=\frac{D(\y,\bar\y)}{\sum_i e(\bar y_i)}.
\end{equation}
We use $0\log0=0$. The expected deviance per bin is $e(m)=2\big(\mathbb{E}[Y\log Y]-m\log m\big)$ for $Y\sim\mathrm{Poisson}(m)$.
We calculate $e(m)$ by exact summation for $m\le300$ and an asymptotic expansion above 300, then tabulate it on a log grid for interpolation.
At low counts it can differ from the large-count value of one per bin.
The denominator uses each estimate's own predicted bin counts, so $\rho\approx1$ serves as a heuristic target.

\paragraph{Lesions and masks.} Lesions are inserted on the 1\,mm grid before simulation, with the generator of the original set-up:
1, 2 or 3 ellipses per slice with probabilities 1/2, 1/3 and 1/6, semi-axes $\max(\text{Poisson}(10), 4)$\,mm, random orientation and
centres inside the head mask eroded by 20\,mm and by the larger semi-axis. A hot lesion has a peak activity of 1.3--1.8 times the slice
maximum (uniform), is blurred by a Gaussian with $\sigma$ uniform in 1--3\,mm and is combined with the image by the voxel-wise maximum;
a cold lesion multiplies the local uptake by $1-(1-f)m$, with $m$ the blurred ellipse (peak 1) and $f$ uniform in 0.2--0.5. The
background region of a slice is the union of 20\,mm dilations of its lesions inside the eroded head mask, minus 8\,mm dilations of all
lesions; lesion and background regions are downsampled with the images. The brain mask keeps the voxels enclosed by the skull (scalp and
skull classes removed, grey- and white-matter components kept, holes filled), downsampled to 2\,mm and thresholded at 0.5; for the
unseen subjects the tissue classes are identified with the T1 image. Lesions with less than 90\,\% of their area in the brain mask are
not scored, slices without brain voxels get no brain metrics, and slices whose background variability lies outside MLEM's
contrast--noise curve get no contrast difference.

\end{document}